%% file: paper.tex
\documentclass{article}
\usepackage[T1]{fontenc}
\usepackage{microtype,graphicx,booktabs,array}
\usepackage{amsmath,amssymb,amsthm,mathtools}
\usepackage{algorithm,algorithmic}
\usepackage{xurl}
\usepackage{hyperref}
\usepackage[preprint]{icml2027}
\newcommand{\preprintdate}{21 December 2026}
\makeatletter
\renewcommand{\ICML@preprint}{\textit{Preprint. \preprintdate.}}
\makeatother
\newcommand{\codeurl}{https://github.com/absentia-labs/spectral-sampling}
\newcommand{\codelabel}{\texttt{github.com/absentia-labs/\allowbreak
  spectral-sampling}}
\newcommand{\codetag}{v1.0}
\hypersetup{pdfsubject={Preprint}}
\newtheorem{proposition}{Proposition}
\newtheorem{theorem}[proposition]{Theorem}
\newtheorem{lemma}[proposition]{Lemma}
\newtheorem{corollary}[proposition]{Corollary}
\icmltitlerunning{Unbiased Covariance, Biased Spectrum}
\begin{document}
\twocolumn[
\icmltitle{Unbiased Covariance, Biased Spectrum:\texorpdfstring{\\}{ }Sampling in Spectral Regularization}
\begin{icmlauthorlist}
\icmlauthor{Fariborz Taherkhani}{abs}
\icmlauthor{Rohola Zandie}{abs}
\icmlauthor{Farhan Khodaee}{abs}
\end{icmlauthorlist}
\vskip 0.07in
{\centering\small Code and data: \href{\codeurl}{\codelabel}\par}
\icmlaffiliation{abs}{Absentia Labs}
\icmlcorrespondingauthor{Fariborz Taherkhani}{fariborztaherkhani@gmail.com}
\icmlkeywords{molecular representation learning, spectral regularization, covariance estimation, potency prediction}
\vskip 0.3in
]
\printAffiliationsAndNotice{}
\begin{abstract}
\looseness=-1
Spectral regularizers act on minibatches, but their intended target may be the covariance of an entire molecular library. Repeated activity measurements create unequal state inclusion probabilities, and even an unbiased covariance estimate can yield a biased spectral slope. We specialize finite-population covariance analysis to derive an exact sampling variance and sufficient bounds for log-rank slopes and losses, and construct populations with identical covariance but opposite slope biases. A local curvature expansion identifies the term canceled by two-size extrapolation; at one molecular checkpoint, this retrospective diagnostic reduces absolute slope discrepancy from 0.0300 to 0.0060. In a potency regressor with separate activity-row and uniform-state streams, five paired runs reduce the full-state exponent's standard deviation from 0.0668 to 0.0095, while primary scaffold-held-out RMSE changes from 0.9003 to 0.8953 (nominal paired 95\% interval for the change: $[-0.0116,0.0016]$) and all-row RMSE increases by 0.0018. These results support geometric control on one molecular split; they do not establish a predictive benefit or a training guarantee from the fixed-checkpoint theory.
\end{abstract}

\section{Introduction}
A molecule measured against twelve protein targets contributes twelve supervised examples but may contribute only one molecular state to a representation library. This distinction matters when training a predictor together with a spectral regularizer. An activity loss averages over measurements; a library-level covariance averages over states. Deduplicating the states in an activity batch does not reconcile these populations, because frequently measured states remain more likely to enter the batch.

Power-law regularizers encourage ordered covariance eigenvalues to decay at a prescribed rate \citep{nassar2020robustness}; related diagnostics assess learned representations \citep{agrawal2022alphareq,garrido2023rankme}. Applying such a regularizer raises two separate questions: which population does the sampler represent, and how accurately does the batch statistic estimate that population's spectrum? Uniform state sampling addresses the first question at a fixed checkpoint. It does not answer the second: eigendecomposition, ordering and logarithms are nonlinear. A prescribed exponent is therefore incomplete without a population, rank window, numerical shift and sampling design.

We study this distinction for a fixed finite library, then evaluate its implications in a molecular potency regressor. Our contributions are:
\begin{itemize}
\item \textbf{A finite-population error analysis.} We specialize classical covariance projection to obtain an exact design variance, a window-specific slope and loss bound, and a sufficient batch-size criterion. These are estimation results for frozen representations.
\item \textbf{A characterization of nonlinear bias.} Equal population covariances can produce opposite expected slope errors. A signed curvature expansion explains which component two-size extrapolation cancels and which remains.
\item \textbf{An empirical separation of geometry and prediction.} A two-stream implementation substantially reduces variation in the trained spectrum across five paired seeds. Its small primary-test improvement is uncertain, and the all-row point estimate is unfavorable.
\end{itemize}

The molecular comparison tests the complete spectral intervention against its zero-weight counterpart. It does not isolate a sampler effect: an earlier row-sampled pilot also used a different batch size, target and penalty strength. The theoretical analysis explains what a sampled spectrum can estimate; held-out labels separately determine whether controlling that spectrum helps prediction.

\input{theory}

\input{architecture}

\section{Empirical Evaluation}
\label{sec:spectral-results}
\input{calibration}
\input{results}
\input{related}

\section{Discussion and Limitations}
\paragraph{What is controlled.}
Uniform state sampling defines a clear finite-library covariance target. The remaining nonlinear error depends on how states support the eigendirections, not only on the covariance itself. The opposite-bias construction and checkpoint-dependent calibration offsets make a universal slope correction untenable. In practice, the population, shift and fitting window should be reported together, and batch diagnostics should be checked against full-state spectra at frozen checkpoints.

\paragraph{What is established empirically.}
The intervention makes the fitted spectrum straighter and more consistent across the observed runs. Effective rank remains nearly unchanged, and predictive error depends on the evaluated cohort. A target exponent of 1.47 is a calibration choice, not an established optimum for potency. The retrospective loss decomposition identifies how the measured geometry changed; it does not identify which loss component caused a predictive change.

\paragraph{Limits of the evidence.}
The study uses one library, one scaffold partition, one backbone and one rank window. Seed 53 informed target calibration and strength selection and is included among the five reported pairs. The intervals describe seed variation on this fixed split, with nominal coverage unestablished after that reuse. The bound has not been evaluated on the molecular checkpoints and is conservative in the synthetic study. It applies to fresh subsets of a fixed state array, whereas online training updates the encoder between permutation blocks. The release reproduces aggregate analyses but lacks the inputs needed to rerun neural training or reconstruct the main test scores from individual predictions.

The most informative follow-up is a prospectively locked comparison of zero penalty, free-slope residual $Q$, slope mismatch $v_x(a-\widehat\alpha)^2$, and their sum on additional scaffold or temporal splits. Separate sampler comparisons should match batch size and tuning budget. Retaining state arrays and paired predictions would enable molecular validation of the error bound and uncertainty estimates across scaffolds (Appendix~\ref{app:design}).

\section{Conclusion}
A uniform covariance estimator need not give an unbiased spectral slope. Finite-population variance and window-specific perturbation analysis provide sufficient estimation bounds, while state-support constructions show why the direction of slope bias cannot be inferred from covariance alone. The molecular experiments demonstrate control of the fitted spectrum across five runs. Its mixed held-out prediction results leave the practical value of that control unresolved.

\section*{Impact Statement}
This work evaluates internal representations used for molecular potency prediction. The main practical implication is methodological. A model comparison can favor different methods when the supported targets and the less well-supported targets receive different weights. Deployment in a specific chemical series would require direct predictive validation on that series.

\section*{Code and Data Availability}
The source of this paper, the locked per-seed records every reported number is
derived from, and the full verification suite are available at
\href{\codeurl}{\codelabel}, tagged \texttt{\codetag} for this
preprint, released under CC BY 4.0 except for the bundled \LaTeX{} styles,
which keep their own terms. The activity measurements are ChEMBL37
\citep{zdrazil2024chembl,chembl37} and the conformers are the released ChEMBL3D
deposit \citep{chembl3d}; the backbone is the published Uni-Mol2 model
\citep{ji2024unimol}. What this release does \emph{not} contain is stated
precisely in the reproducibility paragraphs of
Appendices~\ref{arch:appendix} and~\ref{app:spectral-audit}: the indexed
regression table, the conformer caches, the split identifiers, the ten trained
checkpoints and the row-level test predictions are not redistributed, so the
neural training and the scoring of individual predictions cannot be replayed
from this package. The trainer those runs used belongs to a private
repository and is not released; what this paper claims is the regularizer and
the sampling analysis, and both are specified here in full and checked by the
suite.

\section*{Reproducibility Statement}
Every figure and every derived table in this paper is written by a script in
\texttt{reproduce/} from the six locked CSVs in \texttt{reproduce/data/}, whose
digests are pinned in \texttt{DATA\_SHA256.json} against the archive they came
from. \texttt{check\_math.py}, \texttt{verify\_finite\_spectrum.py} and
\texttt{verify\_batch\_planning.py} check the identities, the exact design
variance, the curvature remainder and the batch-planning certificate against
exhaustive small-population enumeration; \texttt{audit\_spectral\_results.py},
\texttt{archived\_math\_analysis.py} and \texttt{seed\_influence.py} re-derive
the reported per-seed and cohort statistics from those CSVs;
\texttt{audit\_prose\_numbers.py} re-derives the numerals printed in the prose
from the same records, and \texttt{check\_revision.py} checks that the delivered
source is complete and self-consistent.
\texttt{build\_package\_manifest.py} is the single definition of the delivered
set and pins a digest for every file in it, and
\texttt{clean\_rebuild\_check.py} rebuilds this document from those files alone
in an empty directory; with the build date pinned, the result is byte-identical
to the delivered PDF, as is a build from the arXiv tarball.
\texttt{VALIDATION.json} records the result of each. The numerical scope these checks do and do not cover is stated
in \texttt{REVIEW\_SCOPE.txt}.

\bibliography{related}
\bibliographystyle{icml2027}
\clearpage
\appendix
\onecolumn
\input{theory_appendix}
\input{architecture_appendix}

\input{results_appendix}
\input{synthetic_appendix}
\input{literature_appendix}
\input{design_appendix}
\end{document}

%% file: theory.tex
\section{Sampling and Spectral Estimation}
\label{sec:math-theory}

\subsection{Sampling Population and Spectral Objective}
Let $h_1,\ldots,h_S\in\mathbb R^d$ be the representations of $S$ indexed molecular states at a fixed checkpoint. A state can contribute several supervision rows. Suppose a uniformly
shuffled row batch contains $b$ of $N$ rows and state $i$ occurs $m_i$ times.
Its inclusion probability after deduplication is
\begin{equation}
 q_i=1-\binom{N-m_i}{b}\big/\binom{N}{b}.
 \label{eq:math-inclusion}
\end{equation}
The probability increases with multiplicity until it saturates. Deduplication
limits a state to one contribution once selected, but its chance of selection
still depends on how many indexed activity rows it contributes. Moreover, a centered covariance
weights \emph{pairs} of included states. Appendix~\ref{app:math-sampling}
gives the exact weights for a random number of distinct states. This is why
simply substituting the individual $q_i$ as covariance weights gives the wrong
finite-batch estimator in general.

Freeze the $S$ training-state vectors before sampling. Let $C_U$ be their
covariance, centered at their uniform mean and divided by $S-1$. For a
fresh uniform size-$B$ state batch, $\mathbb E_I C_I=C_U$ exactly.
Eigendecomposition, ordering and logarithms enter the next step. Consequently
this matrix identity gives no unbiasedness guarantee for the fitted
exponent. We can measure the distinction by recomputing the statistic under
both designs at the same checkpoint.

\paragraph{The spectral objective.}
Let $W=\{5,\ldots,64\}$, $K=|W|$, $x_k=\log k$ and
$y_k=\log(\lambda_k+\epsilon)$, using descending covariance eigenvalues.
Write $\bar x,\bar y$ for window means and $v_x=K^{-1}\sum_{k\in W}(x_k-\bar x)^2$.
The penalty with target $a$ fits a free intercept,
\begin{equation}
 D(a)=\min_{c\in\mathbb R}K^{-1}\sum_{k\in W}(y_k+a x_k-c)^2.
 \label{eq:math-loss}
\end{equation}
Let $\widehat\alpha=\arg\min_a D(a)$ and $Q=D(\widehat\alpha)$.
Orthogonality of the fitted residual to centered log-rank gives
\begin{equation}
 D(a)=Q+v_x(a-\widehat\alpha)^2.
 \label{eq:math-objective-decomp}
\end{equation}
$Q$ measures the departure from a straight line after fitting both intercept
and exponent. The second term measures the penalty for prescribing its
slope. This distinction survives minibatching. For random $I$ write
$\mu_B=\mathbb E_I\widehat\alpha_I$. Then
\begin{align}
 \mathbb E_I D_I(a)={}&\mathbb E_I Q_I+v_x\operatorname{Var}_I(\widehat\alpha_I)
 \notag\\
 &+v_x(a-\mu_B)^2 .
 \label{eq:math-expected-loss}
\end{align}
The objective can fall through any of these three quantities. In particular,
calibrating $a$ against $\mu_B$ at a baseline checkpoint does not fix the
population slope after training. The difference $a-\widehat\alpha_U$ is the sum
of the remaining batch-target discrepancy $a-\mu_B$ and the checkpoint-specific
offset $\mu_B-\widehat\alpha_U$. Batch variability in
Eq.~\eqref{eq:math-expected-loss} is at a fixed encoder. Across-seed
variability refers to different trained encoders.

\input{finite_theory}

%% file: finite_theory.tex
\subsection{Finite-Population Error and Nonlinear Bias}
\label{sec:transfer}
At a fixed checkpoint let $C=C_U$ and $V_B=\mathbb E_I\|C_I-C\|_F^2$. The expectation is over a fresh uniform set of $B$ states. A batch from an updating encoder can be dependent on the optimization history. For any covariance $G$, let $D_G(a)$ and $\widehat\alpha_G$ be the loss and fitted exponent in Eq.~\eqref{eq:math-loss} using a common log shift $\epsilon\ge0$. Here $W$ contains $K\ge2$ distinct ranks in the representation and $k_+=\max W$.

\begin{theorem}[Finite-population transfer]\label{thm:transfer}
Fix $S\ge4$ state vectors and $2\le B\le S$. Choose a failure probability $0<\delta<1$ and set
\[
 t=\sqrt{V_B/\delta},\qquad \tau=\lambda_{k_+}(C)+\epsilon.
\]
Write $\ell(r)=-\log(1-r)$ for $0\le r<1$. If $t<\tau$, with probability at least $1-\delta$,
\begin{align}
 |\widehat\alpha_{C_I}-\widehat\alpha_C|
 &\le \frac{\ell(t/\tau)}{\sqrt{K v_x}},\label{eq:transfer-slope}\\
 |\sqrt{D_{C_I}(a)}-\sqrt{D_C(a)}|
 &\le \frac{\ell(t/\tau)}{\sqrt K} \quad\text{for all }a.\label{eq:transfer-loss}
\end{align}
For $\epsilon>0$, every batch size also satisfies
\begin{equation}
 \sqrt{D_C(a)}\le \sqrt{\mathbb E_I D_{C_I}(a)}
                  +\frac{\sqrt{V_B}}{\epsilon\sqrt K}.
 \label{eq:transfer-expect}
\end{equation}
\end{theorem}

The relevant scale is the smallest shifted eigenvalue in the \emph{fitted window}. A nearly singular covariance outside that window is permitted. The local bound requires no separation between adjacent eigenvalues. For $\epsilon=0$, the window statistic is defined on the stated event because its selected eigenvalues are positive. It specializes a finite-population second moment and the ordered-eigenvalue perturbation inequality \citep{hoffman1953variation} using the logarithm's modulus of continuity. Since $\ell(r)\le r/(1-r)$, it sharpens the direct derivative bound. The noise level has an exact formula,
\begin{align}
 V_B={}&\frac{4(S-B)}{B(S-1)}\nu_1\nonumber\\
 &+\frac{(S-B)(S-B-1)}{\binom{B}{2}(S-2)(S-3)}\nu_2 .
 \label{eq:variance-main}
\end{align}
Here $\nu_1$ measures the variation of the mean pairwise covariance contribution incident on each state, with the finite-population scaling in Eq.~\eqref{eq:projection-pair}. The term $\nu_2$ measures the residual variation among pairs. Appendix~\ref{app:finite-proof} shows that a full covariance and one radial fourth moment suffice to compute both. Computing those quantities requires a pass over the state population and characterizes the variation of future batches at that checkpoint. The $1/\epsilon$ bound can be loose for the trainer's $10^{-6}$ shift. The compact molecular archive lacks the fourth moment and window floor required to evaluate the local bound at the original checkpoints.

\begin{corollary}[A sufficient spectral batch size]\label{cor:batch-size}
Under Theorem~\ref{thm:transfer}, suppose $\tau>0$. For a desired exponent error $\eta>0$, any $B$ satisfying
\begin{equation}
 V_B\le \delta\tau^2
 \left(1-e^{-\eta\sqrt{K v_x}}\right)^2
 \label{eq:batch-size}
\end{equation}
ensures $\Pr(|\widehat\alpha_{C_I}-\widehat\alpha_C|\le\eta)\ge1-\delta$.
\end{corollary}
Solving Eq.~\eqref{eq:transfer-slope} for $t/\tau$ proves the claim. Both coefficients in Eq.~\eqref{eq:variance-main} are nonincreasing in $B$ and vanish at $B=S$. Thus a search over integer sizes gives the smallest \emph{certified} batch, which can be much larger than a useful empirical batch. Appendix~\ref{app:batch-planning} supplies the simultaneous loss criterion and a checked implementation. This is an estimation certificate for a fixed state array, not a convergence or potency guarantee.
The controlled same-covariance study in Appendix~\ref{app:synthetic-sampling}
illustrates its conservativeness and the effect of state support.

\begin{theorem}[Opposite slope biases at the same covariance]\label{thm:opposite}
Two six-state populations have exactly $C=\operatorname{diag}(4,1)$ and the same full-state exponent $2$ on ranks 1 and 2. Under uniform five-state sampling their expected exponents are $1.902406$ and $2.097594$, with unshifted, positive eigenvalues in every batch. The sign reversal can also occur for an exact power-law population spectrum on the study's ranks 5--64.
\end{theorem}

\begin{figure}[t]
\centering
\includegraphics[width=.98\columnwidth]{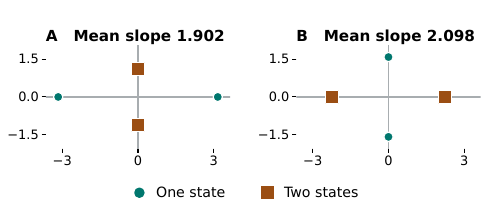}
\caption{Two populations with the same covariance and full-state slope 2. Each panel shows six indexed state embeddings on two coordinate axes, with repeated locations shown as squares. Omitting a uniformly chosen state gives a flatter mean slope in A and a steeper one in B. Both axes use identical scales across the panels.}
\label{fig:bias-example}
\end{figure}
\noindent\emph{Construction.}
Place $n_j/2$ states at each of $\pm\sqrt{5\lambda_j/n_j}\,e_j$ on axis $j$. Use counts $(2,4)$ for the first population and $(4,2)$ for the second (Figure~\ref{fig:bias-example}). A uniformly omitted state reduces the centered sum of squares along its own axis by a factor $1-6/(5n_j)$. The full eigenvalues are identical, but the expected log eigenvalue ratio depends on which axis has fewer supporting states. Appendix~\ref{app:sign-proof} proves the result for both windows. Even an exact full-state spectrum therefore cannot determine the sign of a minibatch correction. Measuring the offset at a reference checkpoint, as in our calibration study, is a substantive part of specifying the training objective.

\paragraph{A local explanation for the bias.}
For a checkpoint with simple eigenvalues on $W$, interpolate from $C$ to a batch by $C(t)=C+t(C_I-C)$ and define $F_B(t)=\mathbb E_I\widehat\alpha_{C(t)}$. Unbiased covariance gives $F'_B(0)=0$. The leading local term is second order. It includes variation in the batch covariance projected onto each population eigendirection and mixing between direction pairs weighted by inverse eigengaps. Let $w_k=(x_k-\bar x)/(Kv_x)$, $s_k=\lambda_k+\epsilon$ and $M_{jk}=\mathbb E_I[(u_j^\top(C_I-C)u_k)^2]$ in an eigenbasis of $C$. The signed coefficient is
\begin{align}
 \tfrac12 F_B''(0)=\sum_{k\in W}w_k\!\left[
 \frac{M_{kk}}{2s_k^2}
 -\sum_{j\ne k}\frac{M_{jk}}{s_k(\lambda_k-\lambda_j)}\right]\!.
 \label{eq:curv-main}
\end{align}
Each $M_{jk}$ has the two batch-size coefficients of Eq.~\eqref{eq:variance-main}. The first is proportional to $1/B-1/S$. Proposition~\ref{prop:curvature} bounds the error of this quadratic approximation under an explicit separation condition. This is the motivation for the two-size diagnostic below.

%% file: architecture.tex
\section{Molecular Potency Experiments}
\label{arch:sec}

\begin{figure*}[t]
\centering
\includegraphics[width=\textwidth]{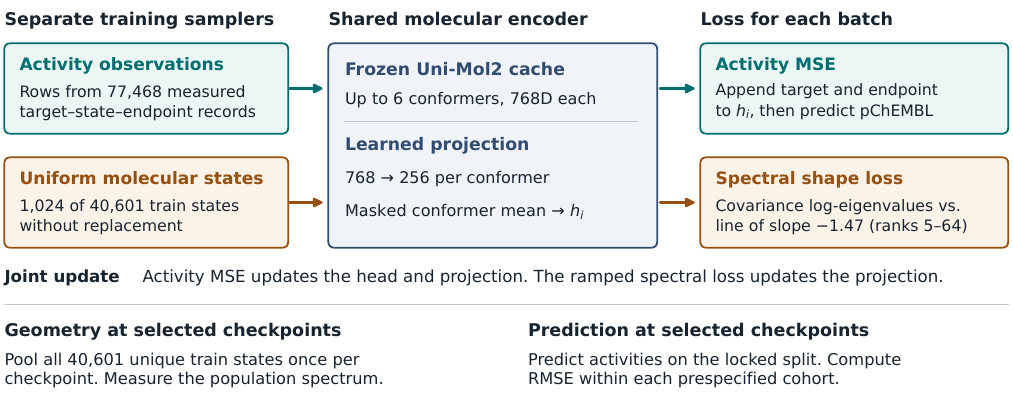}
\caption{Two sampling units share a molecular representation. Each state passes through the same conformer projection and pooling operation. Target and endpoint information enter the activity readout. The spectral branch uses one vector per sampled state. Full-state geometry is evaluated on the training library; potency is evaluated on held-out activity rows.}
\label{fig:workflow}
\end{figure*}

Figure~\ref{fig:workflow} summarizes the shared representation and two training streams.

\paragraph{Representation and prediction.}
Each indexed regression row $j$ associates a molecular state $i(j)$ with a protein target $t_j$, an endpoint $e_j\in\{K_i,K_d\}$ and a potency label $y_j$. For these measurements the pChEMBL value is $-\log_{10}(K / 1\,\mathrm{mol\,L}^{-1})$, where $K$ is the reported inhibition or dissociation constant. One pChEMBL unit corresponds to a tenfold difference in that constant. A state can occur under several target--endpoint contexts. All such rows share one state vector. For each state $i$, the frozen 164M-parameter Uni-Mol2 model \citep{ji2024unimol} supplies a cached vector $u_{ik}\in\mathbb R^{768}$ for each of up to six selected low-energy conformers. A shared trainable projection and a masked mean produce the molecular representation
\begin{align}
 z_{ik}&=\mathrm{LN}_{2}\!\left(\mathrm{GELU}\!\left(W_{\mathrm p}\,\mathrm{LN}_{1}(u_{ik})+b\right)\right),\nonumber\\
 h_i&=\frac{1}{n_i}\sum_{k=1}^{6}m_{ik}z_{ik}\in\mathbb R^{256}.
 \label{arch:latent}
\end{align}
Here $m_{ik}$ indicates a retained conformer, $n_i=\sum_k m_{ik}\geq1$ counts those conformers and $W_{\mathrm p}$ has shape $256\times768$. Pooling after the nonlinearity lets each conformer contribute its projected features, with equal total weight for each state in the subsequent spectral calculation. Target and endpoint enter downstream. We concatenate $h_{i(j)}$, a learned 64-dimensional target embedding and an 8-dimensional endpoint embedding into $c_j\in\mathbb R^{328}$. A layer-normalized MLP maps $328\to256\to128\to1$, with GELU in both hidden layers and dropout after the first. Its scalar output is $\hat y_j$. Thus two targets can have different predictions for exactly the same $h_i$.

\paragraph{Study population.}
The data join ChEMBL37 potency measurements to ChEMBL3D conformers. Across-assay labels for a given state, molecule identifier, target, and endpoint are collapsed by their median. A scaffold-grouped partition keeps all conformers of a state together, yielding 40,601 training, 4,700 validation and 5,131 held-out states. These contribute 77,468, 9,041 and 10,362 indexed prediction rows, respectively. A molecular state is the unit of the covariance. Its repeated target--endpoint observations remain distinct in the prediction loss. Appendix~\ref{arch:appendix} gives the scaffold keys, support rules and cache specification.

\paragraph{Two samples per update.}
The supervised branch shuffles 77,468 training rows and takes batches $J$ of up to 256. The spectral branch separately shuffles the $S=40{,}601$ unique training states and takes successive full blocks $I$ of $B=1{,}024$, discarding the incomplete tail before reshuffling. Each block is marginally uniform among size-$B$ subsets. Blocks in the same permutation are disjoint, so they are not independent; after earlier updates, the next block need not be uniform conditional on the current encoder. The two branches share the projection parameters $\theta$. If $H_I\in\mathbb R^{B\times256}$ stacks their molecular vectors and $P_B=\mathrm{Id}_B-\mathbf1\mathbf1^\top/B$ centers its rows, the branch uses
\begin{equation}
 C_I=(P_B H_I)^\top(P_B H_I)/(B-1).
 \label{arch:cov}
\end{equation}
The activity branch therefore retains the measurement frequencies of the regression problem, while the spectral sampler gives every state the same chance of contributing to each covariance estimate. Each state contributes one projected-and-pooled representation whether it has one recorded measurement or many.

Let $L_{\mathrm{spec}}(C_I)$ denote the centered log-eigenvalue loss of Eq.~\eqref{eq:math-loss}. It fits a line with prescribed slope $-1.47$ and free intercept to ranks 5 through 64 of $C_I$, using $\epsilon=10^{-6}$. Offline full-state diagnostics instead use unshifted positive eigenvalues in float64. The value 1.47 comes from baseline-checkpoint calibration (Section~\ref{sec:two-size}), not from evidence of an optimal potency exponent. Writing $\psi$ for the context embeddings and prediction head, training at epoch $q$ minimizes the sampled loss
\begin{equation}
 \frac{1}{|J|}\sum_{j\in J}(\hat y_j-y_j)^2
       +s_q\,\beta\, L_{\mathrm{spec}}(C_I).
 \label{arch:objective}
\end{equation}
Supervision updates $(\theta,\psi)$. The spectral gradient reaches $\theta$ through the eigenspectrum, covariance and conformer mean. Its direct gradient with respect to $\psi$ is zero. The optimizer clips the combined gradient, so its scaling can still change a head update. Consequently, the intervention adds training computation but zero learned parameters. At inference, a single state, target and endpoint suffice for a prediction. Algorithm~\ref{alg:training} specifies the two-stream update and evaluation boundary.

\paragraph{Matched comparison.}
Both arms train for 30 epochs with AdamW. The comparator sets $\beta=0$. The selected treatment uses $\beta=1$ and zero effective-rank penalty. Epochs 1--5 use $s_q=0$. The schedule then rises in increments of 0.2 and reaches one at epoch 10. An isolated random-number stream serves the spectral branch. Zero-weight and warmup checks in the training record locate the onset of the intervention at epoch six (Appendix~\ref{arch:appendix}). For the main comparison, both arms use the same five seed values, scaffold split, architecture and primary-validation-RMSE checkpoint criterion (Appendix~\ref{arch:appendix}).

%% file: calibration.tex
\subsection{Calibration at a Frozen Checkpoint}
\label{sec:two-size}
\begin{figure*}[t]
\centering
\includegraphics[width=0.96\textwidth]{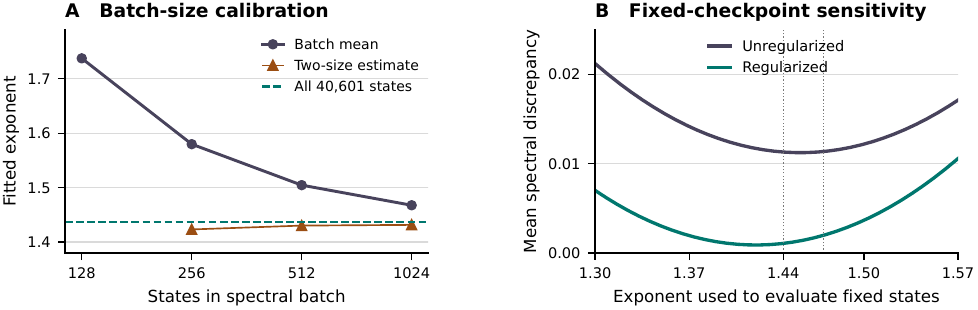}
\caption{Testing the spectral target. A shows the mean over 20 uniform state batches per size from one frozen seed-53 checkpoint. Each triangle extrapolates from its labeled size and the next smaller size. The dashed horizontal line is the directly measured all-state value. B evaluates the same ten trained checkpoints at different target exponents. Each curve averages five full-state losses. The dotted lines mark the full-state evaluation reference 1.44 and batch training target 1.47.}
\label{fig:calibration}
\end{figure*}
At the unregularized seed-53 checkpoint, the exponent measured over all 40,601 training states is $1.437601$. With 20 batches at each of $B=128,256,512,1024$, the four mean exponents are $1.73750$, $1.57985$, $1.50459$ and $1.46762$. The last value motivated the historical training target of $1.47$. At $B=1{,}024$ the corresponding offsets for penalty strengths $0$, $0.1$, $0.3$ and $1.0$ on this seed were $+0.03002$, $+0.03786$, $+0.03877$ and $+0.03564$. The original baseline correction understates the offset at each of the three regularized checkpoints.

Can two batch sizes approximate the measured full-state slope? Following the bias-cancellation idea of \citet{richardson1927deferred,quenouille1956notes}, set $q_B=1/B-1/S$ as in Proposition~\ref{prop:curvature}. For $B_1<B_2$, take the intercept at $q=0$ of the line through the two measured means,
\begin{equation}
 \widetilde\alpha_{12}=
 \frac{q_{B_1}\bar\alpha_{B_2}-q_{B_2}\bar\alpha_{B_1}}
      {q_{B_1}-q_{B_2}} .
 \label{eq:twosize}
\end{equation}
Under the separation and perturbation conditions of Proposition~\ref{prop:curvature}, the leading state contribution cancels exactly. The remaining pair coefficient is $-2(S-B_1)(S-B_2)/[S(S-3)(B_1-1)(B_2-1)]$. Corollary~\ref{cor:two-size} gives the remainder and the effect of a finite number of calibration draws. For the adjacent pairs, in increasing size order, the estimates are $1.42319$, $1.43027$ and $1.43158$ (Figure~\ref{fig:calibration}A). All three fall below the direct measurement. For $512/1024$, absolute error falls from $0.03002$ for the larger batch mean to $0.00602$ for the intercept. The sole checkpoint with measurements at all four sizes is also the one used to choose the training target. This retrospective check measures approximation at that checkpoint. The per-draw calibration records are unavailable, so this improvement has no recoverable Monte Carlo interval and does not establish lower expected squared estimation error. No two-size correction was used to train the regressor.

\paragraph{Which part of the spectral loss changed?}
At the reference $a=1.44$, the five-pair mean free-slope residual $Q$ falls from $0.009704$ to $0.000860$, and the slope-mismatch term in Eq.~\eqref{eq:math-objective-decomp} falls from $0.001599$ to $0.000209$. Thus $86.4\%$ of the decrease in full-state discrepancy comes from straightening the fitted segment. Re-evaluating the same ten frozen checkpoints at $a=1.47$ gives $94.3\%$ (Figure~\ref{fig:calibration}B). Appendix~\ref{app:math-reconstruct} reconstructs both terms from each recorded slope and log-rank $R^2$. These are changes in a geometric loss. Predictive utility is measured on the held-out activity rows.

%% file: results.tex
\subsection{Full-State Geometry}
\paragraph{Evaluation conventions.}
Each selected checkpoint is evaluated on all 40,601 unique training states, weighting each state once. For $p_k=\lambda_k/\sum_j\lambda_j$, we report leading share $p_1$ and covariance effective rank $\exp(-\sum_k p_k\log p_k)$, with $0\log0=0$. The terminal LayerNorm and conformer mean limit unshifted covariance rank to 255 in 256 dimensions. Low middle-rank loss alone neither prevents a dominant leading mode nor guarantees label information (Appendix~\ref{app:math-risk}).

\begin{figure*}[t]
\centering
\includegraphics[width=0.96\textwidth]{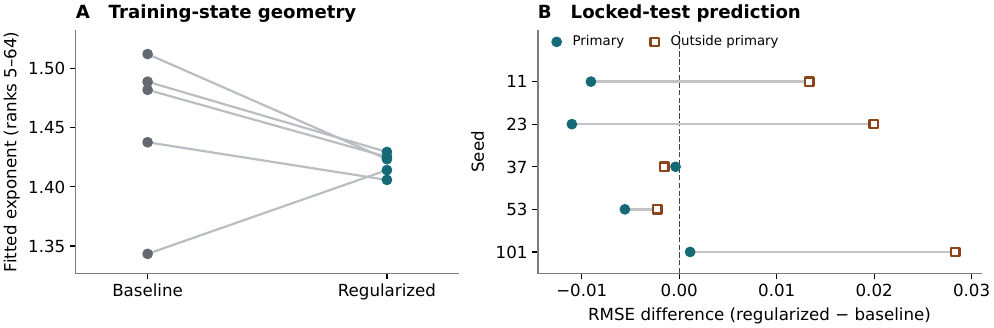}
\caption{Geometry and held-out prediction for the same five paired seeds. A: each line connects the baseline and regularized full-training-state exponents. B: paired RMSE changes in the primary cohort and its disjoint complement. Values left of zero favor regularization. The outside-primary cohort is a retrospective decomposition of the frozen test scores.}
\label{fig:spectral-pairs}
\end{figure*}

\paragraph{Control across paired runs.}
Unregularized exponents span 1.3433--1.5121; regularized exponents span 1.4058--1.4294 (Figure~\ref{fig:spectral-pairs}A). Their sample standard deviation falls from 0.06685 to 0.00950, an 85.8\% reduction across the five observed pairs. This is variability across trained encoders, distinct from batch variability at a frozen encoder. The regularized mean exponent is 1.4196, below the batch training target of 1.47. All five regularized models have a higher log-rank fit $R^2$ and a lower leading variance share than their paired baselines; mean leading share falls from 12.97\% to 11.10\%. Mean effective rank changes by $-0.10$ from 37.52 (nominal paired 95\% interval $[-2.88,2.69]$). These results support more consistent middle-rank geometry, without a clear increase in overall effective rank.

\paragraph{Controlled sampling check.}
Three synthetic 2,048-state populations share $C=\operatorname{diag}(j^{-1.44})_{j=1}^{16}$ but allocate different numbers of states to each axis. At $B=512$, rare-tail support has smaller exact covariance MSE than balanced support (0.02540 versus 0.02697), yet a larger mean fitted-slope error ($+0.3065$ versus $+0.0304$; Monte Carlo standard errors 0.0612 and 0.0087). Each estimate uses 200 fresh subsets and ranks 5--16. Thus global covariance variance does not order the nonlinear slope biases. For error tolerance 0.1 and failure probability 0.05, the sufficient certificate selects the full population in all three designs (Appendix~\ref{app:synthetic-sampling}).

\subsection{Held-Out Potency}
\paragraph{Endpoints and uncertainty.}
The primary cohort contains test rows from target--endpoint pairs with at least 80 training, 10 validation and 10 test states in the split inventory. The strict subset requires 160, 20 and 20, respectively. These masks use state identities and counts, not held-out potency values. The same ten checkpoints score all 10,362 held-out rows. The primary endpoint and checkpoint identities were fixed before test evaluation. RMSE is computed over rows within each model and cohort, then averaged over seeds; each interval uses the five regularized-minus-baseline differences. These intervals quantify only nominal training-seed uncertainty on this split. They do not measure uncertainty across scaffolds or account for reuse of seed 53 in development.

\begin{table*}[t]
\caption{Held-out RMSE in pChEMBL units, averaged over five paired seeds. Intervals are nominal two-sided 95\% paired $t$ intervals with four degrees of freedom. Wins count negative paired changes. The last row is reconstructed retrospectively; the three prespecified cohorts above it overlap.}
\label{tab:spectral-cohorts}
\centering\small
\begin{tabular}{@{}lrrrrrl@{}}
\toprule
Cohort & Rows & Baseline & Regularized & Mean change & Wins & 95\% interval\\
\midrule
Primary & 6,398 & 0.9003 & 0.8953 & $-0.0050$ & 4/5 & $[-0.0116,\;0.0016]$\\
Strict & 5,400 & 0.8873 & 0.8826 & $-0.0047$ & 4/5 & $[-0.0118,\;0.0023]$\\
All & 10,362 & 0.9430 & 0.9448 & $+0.0018$ & 2/5 & $[-0.0059,\;0.0096]$\\
\midrule
Outside primary (post hoc) & 3,964 & 1.0080 & 1.0195 & $+0.0116$ & 2/5 & $[-0.0051,\;0.0282]$\\
\bottomrule
\end{tabular}
\end{table*}

Primary validation RMSE decreases from 0.88301 to 0.87576. On the locked primary test, the mean paired change is $-0.00499$, a 0.55\% reduction from baseline. Four seeds improve and one worsens, but the interval includes zero (Table~\ref{tab:spectral-cohorts}). The strict-subset change is similar. The all-row mean changes direction, with an interval that also includes zero. The evidence therefore establishes neither a predictive improvement nor predictive equivalence.

\paragraph{Why the aggregate changes direction.}
Squared-error additivity recovers the disjoint complement from each model's primary and all-row scores (Appendix~\ref{app:spectral-audit}). Averaged within seed before aggregation, MSE changes by $-0.00895$ inside primary and $+0.02358$ outside. The latter group contains 38.3\% of test rows, enough to offset the primary improvement. This is an arithmetic explanation, not evidence that assay support causes the difference: target, endpoint, chemotype and residual scale can all differ between groups. The primary mean remains negative after every single-seed omission; the all-row mean becomes negative when seed 101 is omitted. These are descriptive influence checks, not reasons to exclude a run. Secondary metrics and an affine error decomposition appear in Appendix~\ref{app:spectral-audit}.

%% file: related.tex
\section{Related Work}
\label{sec:related}
\paragraph{Spectral objectives and diagnostics.}
The stimulus-dependent eigenspectra studied by \citet{stringer2019geometry} motivated explicit power-law penalties \citep{nassar2020robustness}. Our objective uses a free-intercept log-rank residual and recomputes the batch eigenspectrum; the earlier penalty uses relative eigenvalue deviations with an anchored scale and a cached full-training eigenbasis. Appendix~\ref{app:literature} makes this distinction precise. $\alpha$-ReQ uses eigenspectral decay to assess representation quality \citep{agrawal2022alphareq}; RankMe uses entropy of normalized singular values \citep{garrido2023rankme}, extending the effective-rank construction of \citet{roy2007effective}. Recent comparative work also studies label-free quality metrics \citep{arputharaj2026comparative}. Our covariance-entropy rank weights \emph{squared} centered-feature singular values. None of these statistics is interchangeable with a predictive error.

\paragraph{Covariance control and task alignment.}
Whitening \citep{ermolov2021whitening}, cross-view redundancy reduction \citep{zbontar2021barlow}, and variance--covariance regularization \citep{bardes2022vicreg} constrain different geometric quantities. Dimensional collapse can persist even in contrastive learning \citep{jing2022collapse}. A middle-rank power-law penalty permits both dominant leading modes and the LayerNorm-induced null direction; it is not a whitening constraint. Kernel learning-curve analyses depend on target alignment as well as the spectrum \citep{bordelon2020spectrum,canatar2021alignment}. These distinctions motivate separate geometry and potency endpoints. Weight-matrix heavy-tail analysis \citep{martin2021implicit} concerns another spectral object. Likewise, inference of a distributional power law \citep{clauset2009power} is distinct from our fixed-window regression functional.

\paragraph{Sampling and nonlinear spectral estimation.}
Within-cluster resampling and informative cluster-size analysis distinguish a uniform group from a uniform observation \citep{hoffman2001within,nevalainen2014inference}. Here a state is the group and its activity rows are members. Covariance is a pair statistic: classical $U$-statistic projection \citep{hoeffding1948class} has a finite-population counterpart \citep{bloznelis2001orthogonal}, which supplies our exact design variance. Sampling-without-replacement concentration \citep{serfling1974probability,bardenet2015concentration,gross2010note} and covariance-operator bounds \citep{koltchinskii2017concentration} provide related foundations. Our bound uses the exact second moment and the fitted window's eigenvalue floor, allowing a direct finite-library calculation. The two-size diagnostic follows classical bias-cancellation principles \citep{richardson1927deferred,quenouille1956notes}; the analysis identifies the state term canceled and the pair term retained.

\paragraph{Molecular evaluation.}
ChEMBL provides repeated activities \citep{zdrazil2024chembl}, and Uni-Mol2 supplies conformer features \citep{ji2024unimol}. Molecular benchmarking requires explicit datasets, splits and endpoints \citep{wu2018moleculenet}. Structural redundancy \citep{wallach2018memorization} and assay composition \citep{avdiunina2025evaluation} can affect the interpretation of scores. Our paired seeds measure training variation on one scaffold partition, a subset of benchmark uncertainty \citep{bouthillier2021variance}. Reporting the held-out cohort reversal and seed-53 selection role addresses the distinction between effect magnitude, uncertainty and model selection \citep{ash2025comparison,cawley2010overfitting}. This study does not establish a benchmark-wide predictive advantage.

%% file: theory_appendix.tex
\section{Derivations for Finite-State Spectral Regularization}
\label{app:math-analysis}

\subsection{Inclusion Weights and Covariance}
\label{app:math-sampling}
In Eq.~\eqref{eq:math-inclusion} we use $\binom{u}{b}=0$ when $u<b$.
The numerator counts batches avoiding the $m_i$ rows of state $i$.
Exchanging one other-state row for a row of state $i$ can only increase
its inclusion probability, strictly when a batch can avoid the state
before the exchange. If $A$ is the distinct-state set of a row batch,
let $T=|A|$ and $M_{ij}=(h_i-h_j)(h_i-h_j)^\top$. For $T\ge2$, expansion
around the sample mean gives
\begin{equation}
 C_A=\frac{1}{T(T-1)}\sum_{i<j}\mathbf 1_{\{i,j\in A\}} M_{ij}.
 \label{eq:math-pair}
\end{equation}
Thus the coefficient of $M_{ij}$ in the conditional expected covariance is
$\mathbb E[\mathbf 1_{\{i,j\in A\}}/(T(T-1))\mid T\ge2]$. Marginal
inclusion probabilities alone cannot supply this joint, size-weighted
quantity. For example, suppose three states have multiplicities $(2,1,1)$
and $b=2$. Conditional on obtaining two distinct states, the three unordered
pairs have probabilities $(2/5,2/5,1/5)$. A uniform two-state draw gives
each pair probability $1/3$.

For a sample of $B\ge2$ states drawn uniformly without replacement from
$S\ge B$ states, the denominator in Eq.~\eqref{eq:math-pair} is fixed at
$B(B-1)$ and pair inclusion is $B(B-1)/(S(S-1))$. Hence
\begin{equation}
 \mathbb E_I C_I=\frac{1}{S(S-1)}\sum_{i<j} M_{ij}=C_U.
 \label{eq:math-unbiased}
\end{equation}
This identity holds conditional on fixed state vectors. If representation
evaluation itself is randomized, conditioning or averaging over that
randomness must be specified separately. The trainer uses disjoint blocks
of a random permutation before reshuffling. Each complete block is marginally
uniform. Conditioning on previous blocks changes the distribution of the
next block, and the projection changes during training. The frozen-vector
calculation does not imply conditional unbiasedness at each optimization
step. The identity concerns the ordinary
finite-population covariance and requires the displayed $S-1$ normalization.

\input{finite_proofs}

\subsection{Log-Rank Loss, Reconstruction and Gradients}
\label{app:math-reconstruct}
Let $x^c_k=x_k-\bar x$ and $y^c_k=y_k-\bar y$. Minimization over the
intercept gives $D(a)=K^{-1}\|y^c+a x^c\|_2^2$. Because $W$ contains
distinct ranks, $v_x>0$ and $\widehat\alpha=-\langle x^c,y^c\rangle/
\|x^c\|_2^2$ is unique. Define $r=y^c+\widehat\alpha x^c$. The normal
equation $\langle x^c,r\rangle=0$ proves
Eq.~\eqref{eq:math-objective-decomp} by expanding the squared norm of
$r+(a-\widehat\alpha)x^c$. Taking expectations and expanding the mean
squared displacement of $\widehat\alpha_I$ proves
Eq.~\eqref{eq:math-expected-loss}. These identities hold with any common
$\epsilon\ge 0$ for which the logged values exist. At $\epsilon=0$, uniform
rescaling of positive eigenvalues contributes a constant to $y$ and leaves
$D(a)$ invariant. At fixed positive $\epsilon$, this invariance need not hold.

For a nonconstant $y$ and $R^2>0$, the least-squares fit with intercept gives
\begin{equation}
 Q=v_x\widehat\alpha^2\frac{1-R^2}{R^2}.
 \label{eq:math-Q}
\end{equation}
Indeed $K^{-1}\|y^c\|^2=Q+v_x\widehat\alpha^2$ and
$R^2=v_x\widehat\alpha^2/(Q+v_x\widehat\alpha^2)$.
For ranks 5--64, $v_x=0.42783013$. We reconstruct $Q$ and the mismatch
term for each archived aggregate spectrum, then average their values
across the five checkpoints per arm. The fraction attributed to $Q$ is
the ratio of the reductions in the two \emph{mean} quantities
$\bar Q$ and $\overline{D(a)}$. As a cross-check at $a=1.47$, the
intervention checkpoint for seed 53 gives a reconstructed global loss of
$0.0028181$, matching the recorded $0.002818$ to its displayed precision.
The log-rank statistics in the archive are rounded. The reconstruction
does not use activity labels. An executable check of the identities and
the aggregate calculations accompanies the source.

\paragraph{Varying the target on frozen checkpoints.}
For one arm $g$ with five fitted exponents $\widehat\alpha_{gs}$, set $\bar\alpha_g$ to their mean. Averaging Eq.~\eqref{eq:math-objective-decomp} gives
\begin{equation}
 \overline D_g(a)=\overline Q_g+v_x\left[(a-\bar\alpha_g)^2+
 \frac15\sum_s(\widehat\alpha_{gs}-\bar\alpha_g)^2\right].
 \label{eq:evalcurve}
\end{equation}
The between-arm difference is affine in $a$ because the quadratic coefficients are identical. The unregularized-minus-regularized difference is $0.01023$ at $a=1.44$ and $0.00938$ at $a=1.47$.

\paragraph{The two loss terms act in different log-spectral directions.}
\label{app:math-grad}
With $y^c$, $x^c$, and $r$ as above, differentiating with respect to the uncentered log-eigenvalues $y$ yields
\begin{equation}
 \nabla_y Q=\frac{2}{K}r,\qquad
 \nabla_y\big[v_x(a-\widehat\alpha)^2\big]=\frac{2}{K}(a-\widehat\alpha)x^c.
\end{equation}
The first identity follows by projecting $y$ off the span of the constant vector and $x^c$. The second follows by differentiating the fitted slope. These gradients are orthogonal because $r^\top x^c=0$. The first component penalizes departures from linearity that cannot be absorbed by changing the fitted slope. The second acts in the centered log-rank direction alone. At a differentiable checkpoint let $J=\partial y/\partial\theta$. For any two log-spectral gradients $g_1,g_2$, the inner product of their parameter gradients is $g_1^\top JJ^\top g_2$. Orthogonality in log-spectrum coordinates therefore does not imply that training each component separately would produce independent changes in the molecular representation. This is why the decomposition permits an audit of the loss and motivates a new ablation, but cannot allocate a percentage of a potency gain to either component.

The gradient also identifies which latent coordinates receive a direct
training signal. With $t_k=y_k+a x_k-\bar y-a\bar x$, the derivative with
respect to a selected, simple eigenvalue is
$g_k=2t_k/[K(\lambda_k+\epsilon)]$. The intercept derivative cancels
because $\sum_{k\in W}t_k=0$. Taking $g_k=0$ outside $W$ and writing
$u_k$ for the eigenvectors gives $G=\nabla_C D=\sum_{k\in W}g_k u_k u_k^\top$.
If $H$ stacks the $B$ state vectors and $P=I-\mathbf 1\mathbf 1^\top/B$,
then $C=H^\top P H/(B-1)$ and
$\nabla_H D=2PHG/(B-1)$. This formula applies on a neighborhood with
simple selected eigenvalues. No assertion of differentiability at tied,
rank-selected eigenvalues is required. Updates to shared projection
parameters can also alter eigenvalues outside the fitted window.

\subsection{Concentration and Label Information}
\label{app:math-risk}
At the terminal LayerNorm, each conformer vector has the form
$u=b+\operatorname{diag}(\gamma)z$, where $\mathbf 1^\top z=0$ even
with a positive normalization stabilizer. The vectors $b,\gamma$ are shared
across all conformers at a fixed checkpoint. The weights in a masked mean
sum to one, so every pooled state vector lies in the affine space
$b+\operatorname{diag}(\gamma)\mathbf 1^\perp$.
Centering removes $b$, giving
$\operatorname{rank}(C_U)\le d-1=255$ before the numerical covariance shift.
With nonzero gains, $\operatorname{diag}(\gamma)^{-1}\mathbf 1$ is an
explicit null direction. Zero gains can further reduce the rank.

For an explicit concentration example for the window penalty, set $\lambda_k=c k^{-a}$ for
 $2\le k<d$, set $\lambda_d=0$, and take $\lambda_1=L\ge \lambda_2$
with $a,c>0$ and $d>64$. The resulting rank is at most $d-1$.
For $\epsilon=0$, $D(a)=0$ on the fitted window at every $L$.
The leading share tends to one as $L\to\infty$, and the entropy effective
rank $\exp(-\sum_k p_k\log p_k)$ tends to one, where
$p_k=\lambda_k/\sum_j\lambda_j$. For positive $\epsilon$,
choose $\lambda_k=c k^{-a}-\epsilon$ on ranks $2,\ldots,d-1$ with
$c>\epsilon d^{a}$ to retain this construction. A statistic restricted to
middle ranks therefore leaves a dominant mode unconstrained, even at
zero loss.

For the label example let input attributes $X_0,\ldots,X_d$ be mutually
independent uniform signs and set $Y=X_0$. For positive scales
$\lambda_1,\ldots,\lambda_d$, define two functions of the same input,
\begin{align*}
 H_A&=(\sqrt{\lambda_1}X_0,\sqrt{\lambda_2}X_2,\ldots,\sqrt{\lambda_d}X_d),\\
 H_B&=(\sqrt{\lambda_1}X_1,\sqrt{\lambda_2}X_2,\ldots,\sqrt{\lambda_d}X_d).
\end{align*}
Both vectors have exactly the same distribution, hence the same covariance
and the same distribution of spectra of independent minibatches.
$Y$ is a linear function of $H_A$, giving zero minimum squared error.
For $H_B$, independence gives $\mathbb E[Y\mid H_B]=0$, so the minimum
error over all measurable heads is $\mathbb E[Y^2]=1$.
To respect the architectural rank bound at width $d$, perform this construction in $d-1$ coordinates and embed both vectors using the same isometry onto $\mathbf 1^\perp\subset\mathbb R^d$. The equal laws and distinct risks are preserved. The example can also be realized on a finite population comprising
all sign patterns with equal weights. The argument makes no empirical
claim about label sufficiency in the chemical data.

%% file: finite_proofs.tex
\subsection{Exact Covariance Noise under State Sampling}
\label{app:finite-proof}
For $i\ne j$, let $L_{ij}=(h_i-h_j)(h_i-h_j)^\top/2$. Both the full and sampled covariances are averages of $L_{ij}$ over unordered pairs. Define the row means $\bar L_i=(S-1)^{-1}\sum_{j\ne i}L_{ij}$ and the two centered components
\begin{equation}
 A_i=\frac{S-1}{S-2}(\bar L_i-C),\qquad
 G_{ij}=L_{ij}-C-A_i-A_j .
 \label{eq:projection-pair}
\end{equation}
Their sums satisfy $\sum_i A_i=0$ and $\sum_{j\ne i}G_{ij}=0$ for each $i$. Write $\nu_1=S^{-1}\sum_i\|A_i\|_F^2$ and $\nu_2=\binom S2^{-1}\sum_{i<j}\|G_{ij}\|_F^2$.

\begin{lemma}[Design variance of the state covariance]\label{lem:exact-variance}
For the sampling law in Theorem~\ref{thm:transfer},
\begin{align}
 V_B &= a_B\nu_1+b_B\nu_2,\label{eq:variance-exact}\\
 a_B &=\frac{4(S-B)}{B(S-1)},\qquad
 b_B=\frac{(S-B)(S-B-1)}{\binom{B}{2}(S-2)(S-3)}.
 \label{eq:design-dials}
\end{align}
The same coefficients hold for any fixed scalar linear functional applied to $C_I-C$, with $\nu_1,\nu_2$ computed from its scalar projections.
\end{lemma}

\begin{proof}
This is the second-order finite-population decomposition specialized to state covariance \citep{bloznelis2001orthogonal}. Averaging Eq.~\eqref{eq:projection-pair} in the selected set $I$ gives
\[
 C_I-C=\frac{2}{B}\sum_{i\in I}A_i+
       \frac{1}{\binom B2}\sum_{i<j\in I}G_{ij}.
\]
For the first term, expanding the squared norm uses one-state inclusion $B/S$, two-state inclusion $B(B-1)/(S(S-1))$ and $\sum_{i\ne j}\langle A_i,A_j\rangle_F=-\sum_i\|A_i\|_F^2$. Its contribution is $a_B\nu_1$. The cross term vanishes. For each $A_i$, the residuals on incident pairs sum to zero, as do those on nonincident pairs. Inclusion probabilities are constant within each of these classes.

For the second term write $T=\sum_{i<j}\|G_{ij}\|_F^2$. The sum of inner products over \emph{ordered} pairs of distinct edges sharing a vertex is $-2T$, by squaring each zero row sum. The sum over disjoint edges is $T$, by squaring the zero total sum. If $p_j=(B)_j/(S)_j$ with falling factorials, the expected squared norm of the unnormalized pair sum is $(p_2-2p_3+p_4)T$. Now $p_2-2p_3+p_4=p_2(S-B)(S-B-1)/((S-2)(S-3))$. Dividing by $\binom B2^2$ gives the second term. The argument uses only bilinearity of an inner product, hence it applies to the scalar case.
\end{proof}

\paragraph{Evaluation from the state matrix.}
Let $z_i=h_i-\bar h$, $M=S^{-1}\sum_i z_i z_i^\top$ and $m_4=S^{-1}\sum_i\|z_i\|_2^4$. The full covariance is $C=S M/(S-1)$ and $A_i=S(z_i z_i^\top-M)/(2(S-2))$. Consequently
\begin{align}
 \nu_1 &=\left(\frac{S}{2(S-2)}\right)^2(m_4-\|M\|_F^2),\\
 \nu_2 &=\frac{S}{S-1}\left[\frac{m_4+(\operatorname{tr}M)^2}{2}+\|M\|_F^2\right]
        -\|C\|_F^2-\frac{2(S-2)}{S-1}\nu_1 .\label{eq:moment-eval}
\end{align}
For the second identity, the mean of $\|L_{ij}\|_F^2$ over distinct pairs equals the bracketed term times $S/(S-1)$. Expand $\|z_i-z_j\|^4/4$ under two independent uniform state indices and use $\sum z_i=0$. Pairs with identical indices contribute zero. Subtract $\|C\|_F^2$ and apply Eq.~\eqref{eq:variance-exact} with $B=2$. Two passes over the state array suffice. No pair table is needed.

\begin{proof}[Proof of Theorem~\ref{thm:transfer}]
By Markov's inequality, $\|E\|_F\le t$ with probability at least $1-\delta$, where $E=C_I-C$. For $V_B=0$ equality of covariances holds almost surely. Write $y_I,y_U$ for the vectors of window log-eigenvalues and $d_k=\lambda_k(C_I)-\lambda_k(C)$. On the stated event $|d_k|\le t<\tau$ and the population's shifted window eigenvalues are at least $\tau$. For $t>0$, convexity of $\ell(r)=-\log(1-r)$ and $\ell(0)=0$ give
\[
 |y_{I,k}-y_{U,k}|\le\ell(|d_k|/\tau)
 \le \frac{|d_k|}{t}\ell(t/\tau).
\]
The first inequality also bounds an upward shift because $\log(1+r)\le-\log(1-r)$. The Hoffman--Wielandt inequality gives $\sum_k d_k^2\le\|E\|_F^2$, hence $\|y_I-y_U\|_2\le\ell(t/\tau)$. For $x^c=x-\bar x\mathbf1$, set $w=x^c/\|x^c\|_2^2$ and let $P$ subtract the window mean. The identities $\widehat\alpha_G=-w^\top y_G$ and $\sqrt{D_G(a)}=\|P(y_G+a x)\|_2/\sqrt K$ yield Eqs.~\eqref{eq:transfer-slope} and \eqref{eq:transfer-loss}. Their event does not depend on $a$. For any batch and $\epsilon>0$ the logarithm is $1/\epsilon$-Lipschitz on the shifted spectra. Taking the $L^2(I)$ triangle inequality in $\sqrt{D_C(a)}\le\sqrt{D_{C_I}(a)}+\|E\|_F/(\epsilon\sqrt K)$ proves Eq.~\eqref{eq:transfer-expect}.
\end{proof}

\paragraph{A batch-size obstruction.}
Before the numerical shift, the sample covariance has rank at most $r=\min(B-1,d-1)$ under the paper's terminal LayerNorm (Appendix~\ref{app:math-risk}). All ranks $Z=\{k\in W:k>r\}$ have the same shifted log value $\log\epsilon$ for $\epsilon>0$. If $|Z|\ge2$, minimizing the loss on these ranks alone yields
\[
 D_{C_I}(a)\ge \frac{a^2}{K}\sum_{k\in Z}(\log k-\overline{\log k}_{Z})^2.
\]
Thus a positive target slope incurs a nonzero loss floor if the fitting window extends at least two ranks into the nullspace. The experimental sizes $B\ge128$ avoid this structural obstruction at rank 64.

\paragraph{An alternative estimator for a deduplicated activity batch.}
Suppose the $b\ge2$ activity rows are sampled uniformly without replacement, $m_i$ is the number of rows for state $i$, and every state occurs. Put $a(m)=\binom{N-m}{b}/\binom Nb$, with impossible binomial choices set to zero. The joint inclusion probability of distinct states $i,j$ is $\pi_{ij}=1-a(m_i)-a(m_j)+a(m_i+m_j)>0$. In the set $A$ of represented states, the pairwise Horvitz--Thompson estimator \citep{horvitz1952sampling} is
\[
 \widetilde C_A=\frac{1}{S(S-1)}\sum_{i<j\in A}
       \frac{(h_i-h_j)(h_i-h_j)^\top}{\pi_{ij}}.
\]
Each term is positive semidefinite. Taking the expectation of its inclusion indicator divided by $\pi_{ij}$ gives one, hence $\mathbb E\widetilde C_A=C$. This identity averages over \emph{all} row batches, including those representing only one state, for which the sum is zero. Rare state pairs can have high weights. Evaluating the subsequent nonlinear loss still involves a batch-to-population discrepancy. The molecular experiments used the separate uniform sampler. The inverse-inclusion estimator was verified by enumeration only.

\subsection{Why the Full Covariance Does Not Determine the Sign of Bias}
\label{app:sign-proof}
\begin{proof}[Proof of Theorem~\ref{thm:opposite}]
Let $e_j$ be orthonormal axes and $n_j$ positive even counts summing to $S$. Place $n_j/2$ observations at each of $\pm\sqrt{(S-1)\lambda_j/n_j}\,e_j$. The mean is zero and the covariance is $C=\operatorname{diag}(\lambda_1,\ldots,\lambda_d)$. When $h_i$ is omitted, the mean of the retained observations shifts by $-h_i/(S-1)$. Accounting for this centering gives
\begin{equation}
 C_{-i}=\frac{S-1}{S-2}\left(C-\frac{S}{(S-1)^2}h_i h_i^\top\right).
 \label{eq:loo-cov}
\end{equation}
Inside the parentheses, only the omitted axis $j$ changes, from $\lambda_j$ to $r_j\lambda_j$, where $r_j=1-S/((S-1)n_j)$. The common scalar in front adds the same constant to each log eigenvalue and cancels from the unshifted fitted slope.

For $S=6$, $(\lambda_1,\lambda_2)=(4,1)$, and either allocation of counts, $4r_1>1$. Both window eigenvalues are positive and retain their order after any omission. Full-state slope is $\log(4)/\log(2)=2$. Omitting from axis 1 adds $\log(r_1)/\log2$ to this value. Omitting from axis 2 subtracts $\log(r_2)/\log2$. The expected change is
\begin{equation}
 \frac{n_1\log(1-6/(5n_1))-n_2\log(1-6/(5n_2))}{6\log 2}.
\end{equation}
Swapping counts $(2,4)$ to $(4,2)$ reverses its sign. The respective expected slopes are $1.90240608$ and $2.09759392$.

For the experimental window take $d=65$, $\lambda_j=j^{-1.44}$, and $n_j=100$ except for one distinguished rank $j_*$ with $n_{j_*}=64$, so $S=6{,}464$. In either assignment $\min_j r_j=1-S/(64(S-1))>(64/65)^{1.44}$. Even the closest adjacent eigenvalues keep their order after a deletion. Set $w_k=(x_k-\bar x)/\sum_{\ell\in W}(x_\ell-\bar x)^2$. Since $\sum w_k=0$, the expected change from the population exponent $1.44$ equals
\begin{equation}
 -w_{j_*}[g(64)-g(100)],\qquad
 g(n)=\frac{n}{S}\log\!\left(1-\frac{S}{(S-1)n}\right).
\end{equation}
The derivative of $Sg(n)$ is $\log(1-u)+u/(1-u)>0$ at $u=S/((S-1)n)\in(0,1)$, by differentiation in $u$ and its value at zero. Thus the sign is the sign of $w_{j_*}$, which is negative for $j_*=5$ and positive for $j_*=64$. The differences are small here. The numerical size of a chemical effect must be measured.

Both signs persist for any prescribed $\epsilon>0$ after common, sufficiently large scaling of all state vectors. Indeed scaling by $c$ replaces the shift by $\epsilon/c^2$ inside the slope, and there are finitely many positive window spectra. Coincident embeddings in the axis construction are also inessential. For each population, perturb the points slightly to make them distinct, center them, and multiply each column vector by $C^{1/2}C_{\rm pert}^{-1/2}$. This invertible change restores $C$ exactly and tends to the identity as the perturbations vanish. Continuity preserves both strict signs.
\end{proof}

\subsection{Finite-Population Moments Governing Local Bias}
\label{app:curvature}
Write $E=C_I-C$, $s_k=\lambda_k(C)+\epsilon$, and let $u_j$ be an orthonormal eigenbasis of $C$. Set $f(C)=\widehat\alpha_C$, $F_B(t)=\mathbb E_I f(C+tE)$ and
$M_{jk}=\mathbb E_I[(u_j^\top E u_k)^2]$. The expectation acts on the squared entry. For $W$ with simple selected eigenvalues define
$\gamma=\min_{k\in W,j\ne k}|\lambda_k(C)-\lambda_j(C)|$ and $\tau=\min_{k\in W}s_k$.

\begin{proposition}[Local slope bias]\label{prop:curvature}
If $\gamma,\tau>0$, then $F'_B(0)=0$ and the quadratic coefficient $F''_B(0)/2$ is given by Eq.~\eqref{eq:curv-main}. This coefficient has the form $a_B\mathcal A+b_B\mathcal B$ with the design coefficients of Eq.~\eqref{eq:design-dials} and two constants depending only on the checkpoint, shift and rank window. If $e=\|E\|_{\rm op}\le\min(\gamma/4,\tau/2)$ for every batch, then
\begin{equation}
 \left|F_B(1)-f(C)-\tfrac12 F''_B(0)\right|
 \le \|w\|_1\,\mathbb E_I e^3
 \left(\frac{16}{\gamma^2\tau}+\frac{8}{\gamma\tau^2}
                  +\frac{8}{3\tau^3}\right).
 \label{eq:curv-rem}
\end{equation}
\end{proposition}

\begin{proof}
For a single batch, differentiation of the normalized eigenvector equation for $C+tE$ gives, at $t=0$,
\[
 \lambda'_k=u_k^\top E u_k,\qquad
 \lambda''_k=2\sum_{j\ne k}\frac{(u_j^\top E u_k)^2}{\lambda_k-\lambda_j}.
\]
These are the usual symmetric eigenvalue variations \citep{tao2012topics}. Simple selected eigenvalues suffice even when there are ties elsewhere. The population of subsets is finite, so derivatives commute with the expectation near zero. In $-\sum w_k\log(\lambda_k(t)+\epsilon)$ the first derivative has mean zero by $\mathbb E E=0$. Applying the second derivative of the logarithm gives Eq.~\eqref{eq:curv-main}. Apply the scalar form of Lemma~\ref{lem:exact-variance} to each $E\mapsto u_j^\top E u_k$ to obtain the two design coefficients.

For the remainder, at an arbitrary $t\in[0,1]$ fix one selected eigenpair and let $g$ be its spectral separation there and $s$ its shifted value. Its reduced resolvent is $R=\sum_{j\ne k}u_ju_j^\top/(\lambda_k-\lambda_j)$, evaluated at $t$. Expanding the eigenvector with its inner product against the current $u_k$ fixed at one, the first two vector coefficients are $REu_k$ and $R(E-\lambda'_k\mathrm{Id})REu_k$. Taking their next inner product with $u_k^\top E$ gives
$\lambda'''_k/6=u_k^\top E R E R E u_k-\lambda'_k u_k^\top E R^2 E u_k$. Hence $|\lambda'_k|\le e$, $|\lambda''_k|\le 2e^2/g$, and $|\lambda'''_k|\le12e^3/g^2$. Differentiating the log three times bounds its third derivative in absolute value by $e^3(12/(g^2s)+6/(g s^2)+2/s^3)$. Weyl's inequality gives $g\ge\gamma-2e\ge\gamma/2$, $s\ge\tau-e\ge\tau/2$. Summing with $|w_k|$, applying the third-order Taylor error factor $1/6$, and averaging proves Eq.~\eqref{eq:curv-rem}.
\end{proof}

\begin{corollary}[What two-size extrapolation cancels]\label{cor:two-size}
Let $2\le B_1<B_2<S$, $q_i=1/B_i-1/S$ and $d_q=q_1-q_2$. Let $T_{12}$ be the intercept in Eq.~\eqref{eq:twosize} formed with the exact design means $F_{B_i}(1)$. Suppose the uniform perturbation condition of Proposition~\ref{prop:curvature} holds at both sizes, and denote the respective right sides of Eq.~\eqref{eq:curv-rem} by $\rho_i$. For the same checkpoint coefficient $\mathcal B$ as in the proposition,
\begin{align}
 b_{12}&=-\frac{2(S-B_1)(S-B_2)}
 {S(S-3)(B_1-1)(B_2-1)},\label{eq:pair-remainder}\\
 |T_{12}-f(C)-b_{12}\mathcal B|&\le(q_1\rho_2+q_2\rho_1)/d_q .
\end{align}
Thus the entire first state contribution to curvature cancels and the residual pair coefficient is known. The total bias can have either sign.
\end{corollary}
\begin{proof}
At each size the proposition gives $F_B(1)=f(C)+a_B\mathcal A+b_B\mathcal B+R_B$, $|R_B|\le\rho_B$. Since $a_B=4S q_B/(S-1)$, the $\mathcal A$ terms cancel exactly. By Eq.~\eqref{eq:design-dials},
$b_B/q_B=2S[(S-2)/(B-1)-1]/[(S-2)(S-3)]$. Subtract the two values and multiply by $q_1q_2/d_q$ to get $b_{12}$ in Eq.~\eqref{eq:pair-remainder}. The triangle inequality gives the remainder.
\end{proof}
\paragraph{Finite calibration replicates.}
For a common $\epsilon>0$, $\mathbb E_I|f(C_I)-f(C)|^2\le\|w\|_2^2 V_B/\epsilon^2$, by the global logarithm bound in the proof of Theorem~\ref{thm:transfer}. With $m_i$ independent fresh subsets \emph{within} each size, put $\sigma_i=\|w\|_2\sqrt{V_{B_i}/m_i}/\epsilon$. Each sample mean has standard deviation at most $\sigma_i$. The root mean square distance of the empirical intercept from $f(C)+b_{12}\mathcal B$ is at most $[q_1(\rho_2+\sigma_2)+q_2(\rho_1+\sigma_1)]/d_q$ by the $L^2$ triangle inequality, allowing dependence across the two sizes. The archived means neither certify the separation condition nor recover the covariance of their sampling errors. Figure~\ref{fig:calibration} is evaluated against the known full-state reference.

\paragraph{Bias cancellation can amplify Monte Carlo variance.}
Let $v_i=\operatorname{Var}(\bar\alpha_{B_i})$ and
$c_{12}=\operatorname{Cov}(\bar\alpha_{B_1},\bar\alpha_{B_2})$ under the actual
calibration design. The empirical intercept in Eq.~\eqref{eq:twosize} obeys the exact identity
\begin{equation}
 \operatorname{Var}(\widetilde\alpha_{12})
 =\frac{q_1^2v_2+q_2^2v_1-2q_1q_2c_{12}}{(q_1-q_2)^2}.
 \label{eq:extrapolation-variance}
\end{equation}
This follows by expanding the variance of a linear combination; it makes no
curvature approximation. Independent calibration at the two sizes sets $c_{12}=0$.
When $S$ is large relative to the batches and $B_2=2B_1$, the weights approach
$(-1,2)$. With equal mean-estimation variances $v$ and independent sizes, the
intercept variance approaches $5v$, versus $v$ for the larger-batch mean.
Closely spaced sizes can be still less stable. Common random subsets change the
covariance term and must be recorded if used. The four archived size means
do not recover their sampling variances or cross-size covariance, so the observed
reduction in absolute error at one checkpoint is not an established reduction
in expected squared estimation error.

\paragraph{Interpreting the offset in terms of ranks.}
If $d_k$ is the batch mean of the logged eigenvalue at rank $k$ minus the full-state log eigenvalue there, the empirical slope offset is $-\sum_{k\in W} w_k d_k$. Write $c=\sum_{w_k>0}w_k$, $G_{\rm early}=\exp[\sum_{w_k<0}(-w_k/c)d_k]$, and $G_{\rm late}=\exp[\sum_{w_k>0}(w_k/c)d_k]$. Then $\bar\alpha_B-\widehat\alpha_C=c\log(G_{\rm early}/G_{\rm late})$ exactly. For ranks 5--64, $c=0.626587$ and the split is between ranks 28 and 29. The four archived offsets correspond to early-to-late geometric distortion ratios $1.614$, $1.255$, $1.113$ and $1.049$ in order of increasing $B$. These ratios describe relative distortion across two groups of ordered eigenvalues. Individual changes and eigendirections cannot be recovered from the scalar exponent.

%% file: architecture_appendix.tex
\section{Experimental Implementation}
\label{arch:appendix}
\paragraph{Population and label units.}
ChEMBL37 activity measurements \citep{zdrazil2024chembl,chembl37} were joined to stereochemically resolved ChEMBL3D states \citep{chembl3d} from the full conformer deposit \citep{chembl3ddata}. That deposit is curated from ChEMBL v34 while the activities are release 37, so their intersection, rather than either release alone, defines the study population: a measured molecule with no deposited conformer contributes no state. The conformer index covers 50,432 states and 300,772 selected conformers. The repaired study records report 108,563 assay-level entries, comprising 92,902 $K_i$ and 15,661 $K_d$ entries. Labels are reduced in two stages. Exact biological replicates, sharing a state, molecule identifier, target, assay and endpoint, are first collapsed by their median; the regression-table builder then takes the median over the remaining assays for each state, molecule identifier, target and endpoint. The final indexed modeling cohort contained 96,871 rows. The scaffold-disjoint split contained 77,468 training rows from 40,601 states, 9,041 validation rows from 4,700 states and 10,362 test rows from 5,131 states. A salted hash assigns each achiral Murcko scaffold to a partition with 80/10/10 target proportions. For an empty Murcko scaffold, the key is the full molecule's canonical non-isomeric SMILES. All conformers of a state stay together. The cohort masks require a target--endpoint pair to have at least (80, 10, 10) unique states across training, validation and test, respectively, for primary eligibility, or (160, 20, 20) for strict eligibility. The split builder computes support from identities in the supervision table before regression indexing. The masks use test membership counts and no held-out potency values. The activity branch trains on all training rows. Only training states enter Eq.~\eqref{arch:cov}. The MSE pools indexed rows without an explicit task-balancing factor.

\paragraph{Prediction head.}
Let $(T_t,E_e)$ denote the learned context vectors, $c_j$ their concatenation with $h_{i(j)}$, and $\operatorname{Drop}$ the training-time dropout operator. The head computes
\begin{align}
 r_{1j} &= \mathrm{GELU}\bigl(W_1\mathrm{LN}(c_j)+b_1\bigr),\nonumber\\
 r_{2j} &= \mathrm{GELU}\bigl(W_2\operatorname{Drop}(r_{1j})+b_2\bigr),\nonumber\\
 \hat y_j&=W_3 r_{2j}+b_3 .
 \label{arch:head}
\end{align}
The training-only target vocabulary includes a fixed zero vector for unseen targets. The two endpoint embeddings are learned. The output bias starts at the mean training pChEMBL and the head uses dropout probability 0.10. The frozen cache records one float32 molecular representation per conformer, extracted with Uni-Mol2 hydrogen removal enabled. The loader expects both pretrained modality caches, but the Uni-Mol2-only forward path bypasses the GCPNet tensors. The molecular projection has 198,912 affine and layer-normalization parameters. The prediction MLP has 117,905. With $T$ observed training targets, the active forward path has $316{,}833+64T$ adjustable scalars, including the two endpoint embeddings and excluding the fixed unknown vector. Both arms have this count. The current projection must still be applied to each state drawn by the spectral sampler. For fixed conformer cap and latent dimension $d$, the centered covariance requires $O(Bd^2)$ arithmetic and a dense symmetric eigendecomposition requires $O(d^3)$. These operation counts exclude the projection and supervised branch.

\paragraph{Estimator calibration and checkpoint choice.}
Before the paired comparison, the study drew 20 uniform batches at each of four sizes (128, 256, 512 and 1,024) from a fixed seed-53 baseline representation, comparing each batch to its full training-state reference. The $B=1{,}024$ mean exponent of 1.4676 and global exponent of 1.4376 motivated the rounded batch target 1.47. This makes the target conditional on the reference checkpoint and the batch size. A separate single-seed sweep held the sampler, schedule and optimizer fixed and varied $\beta\in\{0.1,0.3,1.0\}$. The selected seed-53 treatment achieved its minimum primary validation RMSE at epoch 25 of the 30-epoch trajectory. Its regularization strength was then frozen. The five paired seeds were 11, 23, 37, 53 and 101, including the development seed. Each arm and seed used its own best primary-validation-RMSE checkpoint. The pre-test freeze fixed 30 epochs, activity batch size 256, learning rate $10^{-3}$ and weight decay $10^{-4}$. The trainer uses AdamW and clips the joint gradient norm at 5 before each update. Weight decay reaches every parameter, normalization gains and biases included. Because 77,468 rows do not divide into batches of 256, the last activity batch of an epoch holds 156 rows; the supervised loss is a per-batch mean, so those rows enter the epoch with more weight than a row-uniform average would give them. It retains the first epoch attaining the lowest observed primary validation RMSE. The five baseline and five treatment checkpoints, regression table and conformer index were committed by hash before opening the test scores.

\paragraph{Implementation checks.}
An isolated random-number stream serves the spectral branch, seeded at the run
seed plus a fixed offset of 100,003, so the state permutation is reproducible
and does not depend on the activity shuffling. A zero-weight implementation check reproduced the historical seed-53 training MSE and validation metrics at epoch one. With $\beta=0.1$ the recorded baseline and treatment trajectories agreed for the five warmup epochs and first diverged at epoch six. These checks locate the onset of the intervention in the training record.

\paragraph{Numerical geometry.}
The trainer explicitly symmetrizes the sample covariance, adds $\varepsilon\mathrm{Id}$, and orders the eigenvalues of the shifted matrix by a symmetric eigensolver. It floors each at $\varepsilon$ before taking logarithms. The trainer default is $\varepsilon=10^{-6}$. These training-side steps run in
float32 on the model's device. The offline diagnostic centers the full training-state matrix and computes the covariance and eigenvalues in float64 without the training shift. The fitted exponent uses the logarithms of the positive eigenvalues on ranks 5--64. This numerical distinction matters when applying identities about exact scale invariance.

\paragraph{Reproduction boundary.}
The compact numerical release supports an audit of reported per-seed outcomes. Full prediction-level reproduction requires the indexed regression table, conformer caches, and the matched checkpoint weights. The historical manifest records hashes for the regression table, conformer index and all ten selected checkpoints.

\paragraph{What happened when states came from measurement batches?}
An earlier five-seed development study deduplicated states in each supervised batch and applied a slope penalty with weight 0.1 and target 1.44. It also produced stable slopes, with a complete-state mean of 1.1761 and SD of 0.0098. Its primary validation RMSE was 0.88387, versus 0.88301 for the baseline. Adding an effective-rank penalty moved mean effective rank from 37.52 to 47.55 with primary RMSE 0.88410. Thus tight control across seeds can coexist with a large gap to the intended slope and negligible change in potency error. The later procedure also changed the batch size, target and penalty strength. These stages cannot isolate the predictive effect of changing the sampler alone.

\input{training_algorithm}

%% file: training_algorithm.tex
\subsection{Training and Evaluation Procedure}
\label{arch:algorithm}
Algorithm~\ref{alg:training} summarizes the treatment's mathematical update.
It distinguishes the activity and state sampling units, the shifted training
statistic, and the unshifted full-state diagnostic. It is an algorithmic
specification of the recorded method; the numerical supplement does not
contain the full neural-training inputs or replace the original trainer.

\begin{algorithm}[ht]
\caption{Two-stream spectral regularization (treatment arm)}
\label{alg:training}
\begin{algorithmic}[1]
\REQUIRE Frozen conformer cache $u_{ik}$ and masks $m_{ik}$; training activity rows; $S$ distinct training states; validation rows; fixed $a=1.47$, $\epsilon=10^{-6}$, $W=\{5,\ldots,64\}$, $\beta=1$.
\STATE Initialize projection $\theta$, context/head $\psi$, and isolated sampler random stream; set best validation RMSE to $+\infty$.
\FOR{epoch $q=1,\ldots,30$}
  \STATE Set $s_q=\min\{1,\max\{0,(q-5)/5\}\}$; shuffle the activity rows.
  \FOR{activity batch $J$ of at most 256 rows}
    \STATE Compute $h_{i(j)}$ and $\hat y_j$ by Eqs.~\eqref{arch:latent} and \eqref{arch:head}; set $L=|J|^{-1}\sum_{j\in J}(\hat y_j-y_j)^2$.
    \STATE Take the next full 1,024-state block $I$ from the state permutation; discard any incomplete tail and reshuffle when necessary. The block is drawn on every activity batch, warmup included.
    \STATE Compute pooled state vectors with the current $\theta$ and form $C_I$ by Eq.~\eqref{arch:cov}.
    \STATE Symmetrize $C_I$; order eigenvalues of $C_I+\epsilon\mathrm{Id}$ descending and floor them at $\epsilon$.
    \STATE Add $s_q\beta D_{C_I}(a)$ to $L$, using their logarithms on $W$ and the free intercept in Eq.~\eqref{eq:math-loss}. While $s_q=0$ this term and its gradient vanish exactly.
    \STATE Differentiate $L$; clip the joint gradient norm at 5; update $(\theta,\psi)$ with AdamW.
  \ENDFOR
  \STATE Evaluate primary validation RMSE; retain the first checkpoint attaining the best value so far.
\ENDFOR
\STATE Freeze checkpoint identities and evaluation rules before test scoring.
\STATE Diagnose each frozen checkpoint on all training states in float64, using unshifted positive eigenvalues; score potency on the frozen held-out cohorts.
\end{algorithmic}
\end{algorithm}

The baseline removes the spectral term and uses the same supervised model,
optimizer settings and checkpoint criterion. No spectral statistic or
cross-molecule batch is needed at inference. A permutation block is uniform
marginally, but after earlier updates its unused states can be dependent on
the current encoder. Drawing the block during warmup leaves every warmup
gradient unchanged, but it does advance the permutation, so the block an
update receives depends on the warmup length. The fixed-checkpoint theorems concern a fresh uniform
subset of a frozen state array; they do not assert conditional unbiasedness
of every online training update or convergence of this optimizer.

%% file: results_appendix.tex
\section{Seed-Level Evidence and Cohort Accounting}
\label{app:spectral-audit}

\paragraph{Pairing, selection and uncertainty.}
Each comparison uses seeds 11, 23, 37, 53 and 101 on one scaffold partition. We first calculate RMSE over the rows in a cohort for each checkpoint. We subtract the baseline seed's score from its regularized counterpart and then give each seed equal weight. For five differences $d_s$, the reported interval is $\bar d\pm t_{.975,4}\,s_d/\sqrt{5}$, with sample standard deviation $s_d$. Its coverage requires independent training-seed differences with a sufficiently well approximated normal distribution. Five pairs offer little opportunity to assess that assumption. Because seed 53 also informed calibration and regularization-strength selection, the five-pair interval is a nominal descriptive summary: its 95\% coverage is not established after this reuse. Under a prespecified procedure with independent seeds, this calculation would quantify uncertainty in the mean paired difference due to training randomness at fixed data. It leaves uncertainty about drawing new scaffolds, targets, or partitions unmeasured. On the primary test the two-sided paired $t$ test gives $p=0.1025$ and the exact two-sided sign test gives $p=0.375$. Primary, strict, and all-row results overlap, and several geometry summaries use the same eigenvalues. Intervals for secondary summaries are descriptive and unadjusted.

\begin{table}[ht]
\caption{Global spectra and locked-test prediction for every training seed. The numbers are calculated from the six-decimal per-seed tables. The exponents use all training states. All error changes are regularized minus baseline in pChEMBL units. Outside refers to all rows outside the primary cohort.}
\label{tab:seed-spectra-error}
\centering\small
\begin{tabular}{@{}r rr rrrr@{}}
\toprule
 &\multicolumn{2}{c}{Exponent, ranks 5--64}&\multicolumn{4}{c}{$\Delta$ test RMSE}\\
Seed & Base & Reg. & Primary & Strict & All & Outside\\
\midrule
11  &1.5121&1.4233&$-.00907$&$-.00803$&$+.00024$&$+.01334$\\
23  &1.4819&1.4253&$-.01102$&$-.01048$&$+.00175$&$+.01995$\\
37  &1.3433&1.4141&$-.00039$&$+.00452$&$-.00086$&$-.00154$\\
53  &1.4376&1.4058&$-.00558$&$-.00464$&$-.00422$&$-.00227$\\
101 &1.4888&1.4294&$+.00111$&$-.00507$&$+.01227$&$+.02832$\\
\bottomrule
\end{tabular}
\end{table}

\paragraph{Geometry and the calibration run.}
Across the five seeds the mean change in leading variance share is $-0.01872$ (paired interval $[-0.02732,-0.01012]$), and the change in mid-rank fit $R^2$ is $+0.00944$ ($[0.00362,0.01526]$). The mean exponent shift of $-0.03316$ has a wider interval $[-0.10955,0.04322]$. The 85.8\% contraction concerns the observed \emph{standard deviation} of the exponent, a distinct quantity. Seed 53 contributed to calibration and weight exploration. As a retrospective sensitivity check, its exclusion leaves an exponent SD of 0.07657 for the baseline and 0.00646 with regularization, a 91.6\% reduction among the four remaining pairs. Their mean test RMSE differences are $-0.00484$ on primary and $+0.00335$ over all rows. These four runs still share the dataset and all model-design choices. Omitting seed 53 is a sensitivity analysis, not an independent confirmation of the selected procedure.

\paragraph{Influence of each paired seed.}
Table~\ref{tab:seed-influence} extends the calibration-seed check to every
single-seed omission, using the same frozen six-decimal records. The
primary mean change remains negative in all five omissions, ranging from
$-0.00651$ to $-0.00348$. The all-row mean changes sign when seed 101 is
omitted, from $+0.00183$ over five pairs to $-0.00077$ over the other four.
Thus the primary mean's sign is not determined by one seed, whereas the
all-row mean is sensitive to a single run. These overlapping subsets
are an influence diagnostic; they are not five independent experiments,
new significance tests, or a reason to discard seed 101. The five-pair
interval and the unfavorable full-test point estimate remain the primary
reported comparison.

\begin{table}[ht]
\caption{Retrospective single-seed omission. Every row averages the four
remaining paired RMSE differences, in pChEMBL units; negative favors
regularization. The original five-pair comparison is retained.}
\label{tab:seed-influence}
\centering\small
\input{seed_influence_rows}
\end{table}

\paragraph{Exact disjoint-cohort reconstruction.}
For arm $a$ and seed $s$, write $r_{as,C}$ for RMSE on cohort $C$. Let $A$ denote all test rows, $P$ the primary subset and $O=A\setminus P$. Since the same predictions contribute to all eligible summaries,
\begin{equation}
 r_{as,O}^2 =
 \frac{|A|\,r_{as,A}^2-|P|\,r_{as,P}^2}{|A|-|P|}.
 \label{eq:results-complement}
\end{equation}
We apply Eq.~\eqref{eq:results-complement} within each arm and seed before taking square roots, differences, and seed averages. Propagating the six-decimal rounding of the two input RMSEs gives $[0.011554,0.011563]$ for the mean outside-primary RMSE increase. This interval accounts only for input rounding. The paired-seed 95\% interval for the same increase is $[-0.00507,0.02818]$.

\paragraph{Sensitivity to cohort composition.}
For $C\in\{P,O,A\}$ define $\delta_C=\frac{1}{5}\sum_s(r_{\mathrm{reg},s,C}^2-r_{\mathrm{base},s,C}^2)$. If the primary row fraction is $w$ and the observed within-group errors are held fixed, the mean test MSE difference is $w\delta_P+(1-w)\delta_O$. Here $\delta_P=-0.008954$, $\delta_O=+0.023581$, and $w=6398/10362=0.61745$. The weighted difference is $+0.003492$. The two mean MSEs would coincide at $w=\delta_O/(\delta_O-\delta_P)=0.7248$. This reweighting identity describes how the observed summary depends on cohort composition. Generalization to new data would require within-group errors to remain stable.

\paragraph{Secondary locked metrics.}
The freeze also listed mean absolute error (MAE), Pearson correlation, Spearman rank correlation and predictive $R_y^2=1-\mathrm{SSE}/\mathrm{SST}$. Table~\ref{tab:secondary-stats} gives all four on all three nested cohorts, averaged after computing the metric within each checkpoint. MAE and RMSE have pChEMBL units. The three remaining columns are dimensionless. Predictive $R_y^2$ refers to potency labels and predictions, whereas the $R^2$ in the spectral analysis measures the fit of a log-rank line. All-row MAE is essentially equal across arms despite the higher all-row RMSE, which gives more weight to large residuals.

\begin{table}[ht]
\centering
\caption{Secondary outcomes on the frozen test panel. Each entry is a mean over the same five seeds.}
\label{tab:secondary-stats}
\input{secondary_rows}
\end{table}

\paragraph{Reproduction boundary.}
The supplement includes the four original CSVs containing validation, global-spectral and test summaries, a check against the archived test statistics, and code producing the seed figure and the retrospective calculations. Seed-level test RMSEs are rounded to six decimals. The molecular predictions, test row identifiers, split keys and ten model weights for this comparison are absent from these records. Recomputing seed statistics is possible from the release. Reproducing scores from individual predictions, or estimating uncertainty by sampling held-out scaffolds, requires the underlying files.

\subsection{An Affine Decomposition of Locked Potency Error}
\label{app:potency-affine}
\input{potency_math}
For the empirical distribution over the $n$ rows of a given cohort, all variances use divisor $n$. Each of our recorded models has nonconstant predictions and the labels are nonconstant. Orthogonal projection of $y$ onto the span of $1$ and $p$ gives $p^*=\bar y+(rs_y/s_p)(p-\bar p)$. The squared norm of $y-p^*$ divided by $n$ is $s_y^2(1-r^2)$, since $\operatorname{Cov}(p,y)=rs_ps_y$. The coefficient on the constant term in $p-p^*$ is $\bar p-\bar y$, and the centered part has variance $(s_p-rs_y)^2$. Orthogonality of $y-p^*$ and $p-p^*$ yields Eq.~\eqref{eq:potency-affine}. The projection is a device for analyzing the errors of the fixed predictors. It uses the labels of the cohort being described. It supplies no independently validated recalibrated predictor.

\begin{table}[ht]
\centering\small
\caption{Mean paired change (regularized minus baseline) in the two components of locked MSE, in squared pChEMBL. Components are computed within each seed and summed before rounding. The final column counts paired seeds with a lower best affine residual.}
\label{tab:potency-affine}
\begin{tabular}{@{}lrrrr@{}}
\toprule
Test cohort & Best affine residual & Level and scale & Total MSE & Seeds with lower residual\\
\midrule
Primary & $-0.010533$ & $+0.001579$ & $-0.008954$ & 5/5\\
Strict & $-0.010355$ & $+0.001958$ & $-0.008396$ & 4/5\\
All rows & $+0.000317$ & $+0.003175$ & $+0.003492$ & 3/5\\
\bottomrule
\end{tabular}
\end{table}

\paragraph{Reconstruction from rounded archived metrics.}
For predictive $R_y^2=1-\mathrm{MSE}/s_y^2$, each recorded $(\mathrm{RMSE},R_y^2)$ fixes an interval for the same $s_y^2$ on that cohort. If $(x,z)$ are the stored RMSE and predictive $R_y^2$ and $h=0.5\times10^{-6}$, that interval is $[(x-h)^2/(1-z+h), (x+h)^2/(1-z-h)]$. All denominators in these records are positive. We intersect the intervals across the ten fixed models and use the midpoint. For the primary cohort the intersection is $[1.51936737,1.51936968]$. Combining its endpoints with the rounding bounds on all stored positive Pearson correlations places the primary paired change in best affine residual in $[-0.010535,-0.010530]$, and the corresponding change in level-and-scale penalty in $[0.001574,0.001583]$ after outward rounding. These bounds quantify storage precision only. The wider paired-seed sampling intervals in Table~\ref{tab:spectral-cohorts} address a different source of uncertainty. The archived metrics identify the sum of the level and scale terms, with neither term individually recoverable.

%% file: seed_influence_rows.tex
\begin{tabular}{@{}rrrr@{}}
\toprule
Omitted seed & $\Delta$ primary RMSE & $\Delta$ strict RMSE & $\Delta$ all-row RMSE\\
\midrule
11 & $-0.00397$ & $-0.00392$ & $+0.00223$\\
23 & $-0.00348$ & $-0.00330$ & $+0.00186$\\
37 & $-0.00614$ & $-0.00705$ & $+0.00251$\\
53 & $-0.00484$ & $-0.00476$ & $+0.00335$\\
101 & $-0.00651$ & $-0.00466$ & $-0.00077$\\
\bottomrule
\end{tabular}

%% file: secondary_rows.tex
\begin{tabular}{llrrrr}
\toprule
Cohort & Arm & MAE & Pearson $r$ & Spearman $\rho$ & Predictive $R_y^2$\\
\midrule
Primary & Unregularized & 0.70467 & 0.68771 & 0.66776 & 0.46647\\
Primary & Regularized & 0.69911 & 0.69273 & 0.67390 & 0.47236\\
Strict & Unregularized & 0.69633 & 0.68520 & 0.66649 & 0.46478\\
Strict & Regularized & 0.69132 & 0.69033 & 0.67195 & 0.47049\\
All & Unregularized & 0.72975 & 0.68469 & 0.67524 & 0.45808\\
All & Regularized & 0.72974 & 0.68454 & 0.67561 & 0.45595\\
\bottomrule
\end{tabular}

%% file: potency_math.tex
\paragraph{Which part of the potency error changed?}
On a fixed cohort write $s_y,s_p$ for the empirical standard deviations of labels and predictions, $r$ for their Pearson correlation, and $\bar y,\bar p$ for their means. The squared error has the exact decomposition \citep{murphy1988skill}
\begin{align}
 \mathrm{MSE}={}&\underbrace{s_y^2(1-r^2)}_{\text{best affine residual}}\nonumber\\
 &+\underbrace{(\bar p-\bar y)^2+(s_p-rs_y)^2}_{\text{penalty for prediction level and scale}} .
 \label{eq:potency-affine}
\end{align}
The first term is the residual after the best affine fit of labels to these predictions. On primary rows it falls in all five pairs, by $0.01053$ squared pChEMBL on average. The level-and-scale penalty rises by $0.00158$, partly offsetting that gain. Across all rows both contributions rise, by $0.00032$ and $0.00318$. This identifies which part of the observed MSE changed without altering the forecasts used for the locked test. Table~\ref{tab:potency-affine} gives the paired accounting for each cohort.

%% file: synthetic_appendix.tex
\section{A Controlled Same-Covariance Sampling Experiment}
\label{app:synthetic-sampling}
We supplement the exact small-population checks with a synthetic illustration
at $S=2{,}048$, $d=16$. All three populations have mean zero and exactly
$C=\operatorname{diag}(j^{-1.44})_{j=1}^{16}$. For each axis $j$, allocate
$n_j/2$ points at each of
$\pm\sqrt{(S-1)\lambda_j/n_j}\,e_j$. The balanced population uses
$n_j=128$. The rare-leading population uses $n_1=8$ and $n_j=136$
elsewhere; the rare-tail population instead uses $n_{16}=8$.
Indexed states can share an embedding, as in the exact construction.
These axis populations isolate support allocation; they are not intended
as realistic molecular feature distributions.

\begin{figure}[ht]
\centering
\includegraphics[width=.98\textwidth]{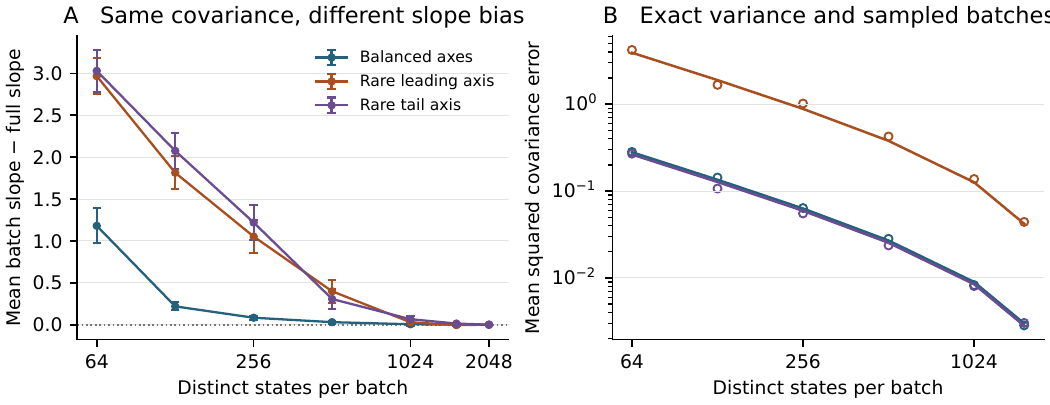}
\caption{Synthetic support allocation changes batch statistics while leaving
the full covariance fixed. A: mean fitted-slope error, with Monte Carlo error
bars over 200 fresh batches per nonfull size. B: exact Frobenius covariance
variance from Eq.~\eqref{eq:variance-main} (lines) and means over sampled
batches (open circles). The full-population endpoint has zero covariance
error and is omitted from the logarithmic vertical axis in B.}
\label{fig:sampling-support}
\end{figure}

We fix ranks 5--16, $\epsilon=10^{-6}$ and a sampling seed of 20261123.
For each population and $B\in\{64,128,256,512,1024,1536\}$, we draw
200 independent uniform subsets without replacement and recompute their
sample-centered covariances. The $B=S$ endpoint is deterministic.
The same population covariance and shifted full-state slope therefore
serve as the reference for every design. Figure~\ref{fig:sampling-support}
reports mean slope error and covariance mean squared error. Error bars
on the slope are $1.96$ times its Monte Carlo standard error; they describe
precision of these finite-population averages, not uncertainty over molecules
or trained models.

At $B=512$, the mean slope errors are $+0.0304$, $+0.3989$, and
$+0.3065$ for balanced, rare-leading and rare-tail support, respectively
(Monte Carlo standard errors $0.0087$, $0.0701$, $0.0612$).
The rare-tail population has slightly \emph{smaller} exact covariance
variance than the balanced population at this size, $0.02540$ versus
$0.02697$, despite its much larger slope error. The Frobenius second moment
controls a sufficient error bound; it does not identify the sign or size
of the nonlinear bias. How covariance fluctuations align with the fitted
eigendirections also matters, as in Eq.~\eqref{eq:curv-main}.

For an exponent tolerance $\eta=0.1$ and failure probability $\delta=0.05$,
Corollary~\ref{cor:batch-size} certifies only $B=S$ in each population.
Yet the observed slope RMSE at $B=1536$ is $0.0418$, $0.0409$ and
$0.0784$, respectively. RMSE and a high-probability error guarantee are
different criteria; the comparison nevertheless illustrates how conservative
the general certificate can be. The experiment confirms neither sharp
constants nor a practical neural-training batch size. It makes the gap
between exact covariance control and a useful log-spectrum estimate visible.
All settings, summaries and the figure generator are supplied in
\texttt{reproduce/synthetic\_sampling\_study.py} and its JSON output.

%% file: literature_appendix.tex
\section{Technical Positioning and Literature Comparison}
\label{app:literature}
The paper connects three questions: which population defines a representation
covariance, how accurately a sampled spectral statistic estimates its
finite-population counterpart, and whether changing that statistic improves
prediction. Keeping these questions separate also clarifies the relation to
existing methods. Table~\ref{tab:related-map} compares the relevant mathematical
objects; it is a conceptual comparison, not a new empirical benchmark.

\begin{table}[ht]
\caption{Closest lines of work and the distinction relevant to this study.
No performance ranking is implied.}
\label{tab:related-map}
\centering\small
\setlength{\tabcolsep}{4pt}
\begin{tabular}{@{}>{\raggedright\arraybackslash}p{.23\textwidth}>{\raggedright\arraybackslash}p{.32\textwidth}>{\raggedright\arraybackslash}p{.40\textwidth}@{}}
\toprule
Line of work & Object or objective & Relation to this paper\\
\midrule
Activation power-law penalty \citep{nassar2020robustness}
& Relative eigenvalue deviations from an anchored decay curve.
& Different loss and batch estimator; the shared premise is explicit control of activation covariance.\\[3pt]
$\alpha$-ReQ; RankMe \citep{agrawal2022alphareq,garrido2023rankme}
& Decay-based or singular-value-entropy representation assessment.
& Diagnostic quality and regularization efficacy are different claims; we evaluate both geometry and potency.\\[3pt]
Whitening; Barlow Twins; VICReg \citep{ermolov2021whitening,zbontar2021barlow,bardes2022vicreg}
& Whitening, cross-view correlation, or coordinate variance and covariance.
& The present loss prescribes middle-rank anisotropy and uses single pooled states without augmented-view matching.\\[3pt]
Finite-population projection \citep{bloznelis2001orthogonal}
& Orthogonal components of statistics sampled without replacement.
& We specialize the second-order projection to covariance and propagate its exact variance through a log-spectrum functional.\\[3pt]
Kernel generalization \citep{bordelon2020spectrum,canatar2021alignment}
& Kernel eigenvalues together with target-eigenfunction alignment.
& Supports evaluating labels separately; our nonlinear trained head is not covered by those kernel learning-curve formulas.\\[3pt]
Molecular evaluation \citep{wallach2018memorization,avdiunina2025evaluation,ash2025comparison}
& Structural redundancy, split design, and meaningful method comparisons.
& One locked scaffold partition supports a conditional paired-seed result, not an unrestricted molecular-performance claim.\\
\bottomrule
\end{tabular}
\end{table}

\subsection{The Closest Explicit Spectral Regularizer}
\citet{nassar2020robustness} penalize relative eigenvalue deviations from a
power-law curve, with an additional one-sided term and its scale anchored at a
chosen rank. Their implementation caches a full-data eigenbasis each epoch and
uses batch covariance projected onto it. Our implementation instead differentiates
the free-intercept log loss on each batch's sorted eigenvalues:
\[
 D_{C_I}(a)=K^{-1}\left\|P_W\bigl(\log(\lambda_W(C_I)+\epsilon)
                    +a\log W\bigr)\right\|_2^2,\qquad
 P_W=\mathrm{Id}-K^{-1}\mathbf1\mathbf1^\top .
\]
The present study's added analysis concerns repeated-state sampling and
finite-population slope error. The molecular results compare our implemented
objective with its zero-weight counterpart; they do not compare performance
against the earlier implementation.

\subsection{Entropy Rank, Spectral Slope, and Whitening}
For a nonzero centered state matrix $H_c$, write its singular values as $\sigma_j$.
One useful way to distinguish entropy conventions is
\begin{equation}
 p_j^{(q)}=\frac{\sigma_j^q}{\sum_\ell\sigma_\ell^q},
 \qquad r_q(H_c)=\exp\!\left(-\sum_jp_j^{(q)}\log p_j^{(q)}\right).
 \label{eq:entropy-conventions}
\end{equation}
The singular-value definition of effective rank \citep{roy2007effective} and
the unsmoothed RankMe functional \citep{garrido2023rankme} use $q=1$ on their
input matrix. Our reported entropy rank uses covariance eigenvalues, hence
$q=2$ on $H_c$. Centering and numerical offsets must also match before
comparing implementations. For singular values $(3,1)$, the two weights are
$(3/4,1/4)$ and $(9/10,1/10)$, giving ranks approximately $1.755$ and $1.384$.
These values describe the same singular spectrum under different conventions.
Trace-to-operator-norm intrinsic dimensions in covariance concentration are
another convention, distinct from entropy rank \citep{koltchinskii2017concentration}.

A whitening transform targets an identity covariance on its supported subspace
\citep{ermolov2021whitening}. Barlow Twins targets identity cross-correlation
between paired views \citep{zbontar2021barlow}. VICReg separately combines
view agreement, a lower variance threshold, and an off-diagonal covariance
penalty \citep{bardes2022vicreg}. Our $a>0$ target intentionally retains
unequal middle-rank variances. Since $W$ omits both leading and sufficiently
small modes, neither full rank nor a small leading share follows from low
$D(a)$. The counterexamples in Appendix~\ref{app:math-risk} state this
limitation without relying on a particular collapse mechanism.

\subsection{Interpreting a Fitted Power Law}
Here $\widehat\alpha$ is a deterministic functional of 60 ordered, shifted
eigenvalues. A small residual $Q$ describes that segment of that matrix.
It does not establish a distributional tail law for independently sampled
observations, the separate inferential problem considered by
\citet{clauset2009power}. A fitted line also does not show that the leading
modes or the omitted tail have the same decay. Heavy-tail studies of neural
\emph{weight} matrices concern learned parameters rather than the covariance
of sampled molecular activations \citep{martin2021implicit}. Spectral object,
centering, sampling distribution, shift and fitting ranks therefore accompany
every reported exponent here.

Similarly, label-free assessment papers provide evidence for particular
representation families and evaluation settings
\citep{agrawal2022alphareq,garrido2023rankme,arputharaj2026comparative}.
They do not identify a universally optimal potency exponent.
The exact equal-feature-law risk construction in Appendix~\ref{app:math-risk}
formalizes why a marginal representation distribution alone cannot identify
its association with an unobserved label.

\subsection{Finite-Library Analysis and Related Concentration Results}
Classical random-matrix limits describe sample eigenvalue distributions under
specified stochastic models \citep{marchenko1967distribution}. Our population
is a fixed, possibly highly non-Gaussian collection of molecular vectors; the
randomness is the selected subset. Sampling without replacement has dedicated
scalar inequalities \citep{serfling1974probability,bardenet2015concentration}
and matrix concentration results \citep{gross2010note}. Matrix tail bounds
for sums \citep{tropp2012user} and covariance-operator concentration
\citep{koltchinskii2017concentration} are useful context, but centering a batch
creates a pair statistic. Treating all its overlapping pair contributions as
independent would be invalid.

The route here is deliberately direct: use orthogonal finite-population
projection \citep{bloznelis2001orthogonal} to calculate
$\mathbb E\|C_I-C\|_F^2$ exactly, use Markov's inequality to obtain a radius,
and transfer that radius to the ordered log-spectrum using
\citet{hoffman1953variation}. This produces a sufficient certificate that may
be conservative. It is not claimed to improve the tail dependence of
existing concentration bounds. The two-population example supplies a
different result: even fixing $C$ leaves the sign of the nonlinear slope bias
undetermined. The local expansion identifies which fourth-order information
enters that sign.

\subsection{Attribution and Scope of the Technical Contribution}
The covariance unbiasedness under uniform sampling, least-squares
orthogonality, inverse-inclusion weighting, eigenvalue perturbation,
and bias-canceling extrapolation use established ideas
\citep{horvitz1952sampling,hoeffding1948class,bloznelis2001orthogonal,
hoffman1953variation,richardson1927deferred,quenouille1956notes,tao2012topics}.
The contribution developed here is their explicit specialization and
connection: an exactly computable finite-state covariance variance; its
window-specific slope and loss guarantee; an opposite-bias construction at
fixed covariance; a signed local coefficient with remainder; and the exact
residual after two-size cancellation. The batch-planning corollary is a direct
operational consequence of the guarantee. The molecular experiment tests
geometric control and predictive error under this sampling-aware setup.
Neither the classical identities nor a universal predictive benefit is
claimed as a new result.

%% file: design_appendix.tex
\section{Operational Consequences and Discriminating Experiments}
\label{app:design}
\subsection{Planning a Spectral Batch at a Fixed Checkpoint}
\label{app:batch-planning}
Let $c_\alpha=\eta\sqrt{K v_x}$ for a desired exponent error $\eta>0$.
For a simultaneous root-loss error $\zeta>0$, define
\[
 r_*=\min\left\{1-e^{-c_\alpha},\ 1-e^{-\zeta\sqrt K}\right\}.
\]
If $V_B\le\delta\tau^2r_*^2$ and $\tau>0$, then on one event of probability
at least $1-\delta$,
\[
 |\widehat\alpha_{C_I}-\widehat\alpha_C|\le\eta,\qquad
 |\sqrt{D_{C_I}(a)}-\sqrt{D_C(a)}|\le\zeta\quad\text{for every }a.
\]
No extra union bound is required because both statements use the same
covariance event. Without a root-loss tolerance, use only the first term.
Each term lies strictly between zero and one, ensuring $t<\tau$.
Both nonnegative coefficients of $V_B$ decrease as $B$ increases: the state
coefficient is proportional to $(S-B)/B$, and the pair coefficient is a
constant times $(S-B)(S-B-1)/(B(B-1))$, with the latter zero at $B=S-1,S$.
The smallest certified integer therefore follows by binary search.
The exhaustive software check covers 36 synthetic settings and 3,321 subsets.
The logarithmic modulus certifies a strictly smaller batch than the derivative
bound in six settings and never a larger one; these are small-population checks,
not molecular experiments.

The released \texttt{plan\_spectral\_batch.py} performs two streaming passes
over an $S\times d$ frozen state array, accumulating $C$ and its radial fourth
moment; it then evaluates the window floor and searches $2,\ldots,S$.
Its cost is $O(Sd^2+d^3+\log S)$ arithmetic and $O(d^2+cd)$ working
memory for a chunk of $c$ rows. A returned value near $S$ diagnoses a
conservative certificate, not a failure of smaller batches in practice.
When $\tau=0$ the unshifted functional is undefined at a window rank and
the program declines certification. The sufficient batch size is recomputed
for each checkpoint; it is not automatically valid along an optimization
trajectory. The numerical implementation uses floating-point moments and
eigenvalues; the theorem is an exact-arithmetic statement, not an interval-arithmetic
certificate. The original study lacks the saved state arrays needed to run
this planner on its ten molecular checkpoints.

\subsection{What the Existing Comparisons Isolate}
Within the final five-seed study, the prediction architecture, state library,
supervised objective and paired initialization scheme are shared. The
comparison tests the implemented uniform-state spectral intervention as a
whole. The earlier activity-row-deduplicated pilot also differed in batch
size, target and strength; its difference from the final study does not
identify a sampler effect. Likewise, decomposing the \emph{value} of the
full loss into $Q$ and slope mismatch does not show what training with
either component alone would do: their neural-parameter gradients need
not be orthogonal (Appendix~\ref{app:math-grad}).

\subsection{A Prospective Experiment to Resolve Predictive Utility}
The relevant uncertainty is whether sampling-aware geometric control yields
a practically useful predictive improvement on new chemistry. A prospective
study should specify a distinct, uninspected molecular panel, with scaffold
or temporal holdout appropriate to the intended application, before fitting
or scoring. This follows the broader distinction between benchmark accuracy
and prospective chemical generalization
\citep{wu2018moleculenet,wallach2018memorization,avdiunina2025evaluation}.

\begin{table}[ht]
\caption{Proposed comparisons. These experiments have not been run in this revision.}
\label{tab:next-experiment}
\centering\small
\begin{tabular}{@{}>{\raggedright\arraybackslash}p{.18\textwidth}>{\raggedright\arraybackslash}p{.40\textwidth}>{\raggedright\arraybackslash}p{.37\textwidth}@{}}
\toprule
Question & Matched comparison & Necessary controls\\
\midrule
What part of the loss helps?
& Zero penalty; $\beta Q$; $\beta v_x(a-\widehat\alpha)^2$; their sum.
& Same input streams, parameter counts, update budget, rank window and validation search budget.\\[4pt]
Does the sampling unit matter?
& Uniform states versus deduplicated activity-row states.
& Match distinct-state batch size where feasible; record exact induced sampling law; separate target and strength selection.\\[4pt]
Does the estimator matter?
& Recomputed batch eigenspectrum versus the earlier cached-basis spectral implementation.
& State population, covariance conventions, checkpoint policy and tuning compute; distinguish estimator and objective changes.\\[4pt]
Does the effect transfer?
& Independently locked scaffold or temporal partitions, with paired repeated training.
& Predeclared primary cohort, task weights, practically meaningful effect size, and all-row secondary outcome.\\
\bottomrule
\end{tabular}
\end{table}

Targets, strengths and rank windows must be selected using training and
validation information only. Comparison of the full loss with its components
should give all arms the same validation budget, since using the full-loss
optimum for every arm can favor that objective. Retain per-state arrays at
calibration checkpoints; full per-draw spectra for both calibration sizes;
and per-row paired predictions with scaffold, state, target and endpoint
identifiers. The first two enable evaluation of the certificate, signed-bias
approximation and extrapolation variance. The last enables uncertainty at
the chemical grouping level in addition to optimization-seed variation
\citep{bouthillier2021variance,ash2025comparison}. Predefine a practical
improvement threshold rather than judging only a $p$ value. Repeated
adaptation to an inspected test panel cannot replace an independent final
comparison \citep{cawley2010overfitting}.